\RequirePackage[svgnames]{xcolor}
\documentclass[11pt,letterpaper]{mystyle}

\usepackage[comma,authoryear,compress]{natbib}
\hypersetup{colorlinks=true,citecolor=YaleBlue}

\usepackage{adjustbox}
\usepackage{flafter}
\usepackage{float}
\usepackage{fontawesome5}
\usepackage{multirow}
\usepackage{placeins}
\usepackage{pgfplots}
\usepackage{wrapfig}
\usepackage{xspace}
\usepackage[capitalize]{cleveref}
\makeatletter
\DeclareRobustCommand\eg{\emph{e.g}\futurelet\@let@token\medtrace@egdot}
\newcommand{\medtrace@egdot}{\ifx\@let@token.\else.\null\fi\xspace}
\makeatother

\definecolor{oursblue}{RGB}{230,242,250}
\definecolor{groupgray}{gray}{0.93}
\newcommand{\grouprow}[2]{\rowcolor{groupgray}\multicolumn{#1}{c}{\textit{#2}} \\ \midrule}
\newcommand{\best}[1]{\textbf{#1}}
\newcommand{\second}[1]{\underline{#1}}

\usepgfplotslibrary{groupplots}
\pgfplotsset{compat=1.16}
\usetikzlibrary{arrows.meta}
\tikzset{
  pics/doc/.style={code={\draw[line width=0.5pt, fill=white, line join=round] (-0.1,-0.13) -- (-0.1,0.13) -- (0.04,0.13) -- (0.1,0.07) -- (0.1,-0.13) -- cycle;
    \draw[line width=0.4pt] (-0.055,0.04) -- (0.055,0.04) (-0.055,-0.01) -- (0.055,-0.01) (-0.055,-0.06) -- (0.03,-0.06);}},
  pics/tag/.style={code={\draw[line width=0.5pt, fill=white, line join=round] (-0.12,0.07) -- (0.04,0.07) -- (0.12,0) -- (0.04,-0.07) -- (-0.12,-0.07) -- cycle; \fill (0.03,0) circle (0.018);}},
  pics/mask/.style={code={\draw[line width=0.5pt, dash pattern=on 0.6pt off 0.6pt] (0,0) circle (0.11); \fill[opacity=0.55] (0.02,0.01) circle (0.055);}},
  pics/steth/.style={code={\draw[line width=0.55pt, line cap=round] (-0.07,0.11) -- (-0.07,0.0) arc (180:360:0.07) -- (0.07,0.11); \draw[line width=0.55pt] (0,-0.07) -- (0,-0.1) arc (180:270:0.04) -- (0.09,-0.14); \fill (0.1,-0.14) circle (0.025);}},
  pics/book/.style={code={\draw[line width=0.5pt, fill=white, line join=round] (0,-0.1) -- (-0.12,-0.07) -- (-0.12,0.11) -- (0,0.08) -- (0.12,0.11) -- (0.12,-0.07) -- cycle; \draw[line width=0.5pt] (0,-0.1) -- (0,0.08);}},
  pics/spark/.style={code={\fill (0,0.13) .. controls (0.02,0.02) .. (0.13,0) .. controls (0.02,-0.02) .. (0,-0.13) .. controls (-0.02,-0.02) .. (-0.13,0) .. controls (-0.02,0.02) .. cycle; \fill (0.1,0.1) circle (0.02);}},
  pics/check/.style={code={\draw[line width=0.6pt] (0,0) circle (0.11); \draw[line width=0.8pt, line cap=round, line join=round] (-0.05,0) -- (-0.01,-0.045) -- (0.055,0.045);}},
  pics/db/.style={code={\draw[line width=0.5pt, fill=white] (-0.1,0.09) -- (-0.1,-0.09) arc (180:360:0.1 and 0.035) -- (0.1,0.09); \draw[line width=0.5pt, fill=white] (0,0.09) ellipse (0.1 and 0.035); \draw[line width=0.4pt] (-0.1,0.0) arc (180:360:0.1 and 0.035);}},
  pics/shield/.style={code={\draw[line width=0.6pt, fill=white, line join=round] (0,0.14) -- (0.11,0.1) -- (0.11,0.0) .. controls (0.11,-0.08) .. (0,-0.14) .. controls (-0.11,-0.08) .. (-0.11,0.0) -- (-0.11,0.1) -- cycle; \draw[line width=0.7pt, line cap=round, line join=round] (-0.045,0) -- (-0.01,-0.04) -- (0.05,0.04);}},
  pics/funnel/.style={code={\draw[line width=0.6pt, line join=round] (-0.12,0.1) -- (0.12,0.1) -- (0.03,-0.01) -- (0.03,-0.12) -- (-0.03,-0.09) -- (-0.03,-0.01) -- cycle;}},
  pics/images/.style={code={\draw[line width=0.5pt, fill=white, rounded corners=0.6pt] (-0.07,-0.05) rectangle (0.13,0.12); \draw[line width=0.5pt, fill=white, rounded corners=0.6pt] (-0.13,-0.12) rectangle (0.07,0.05); \draw[line width=0.4pt, line join=round] (-0.11,-0.1) -- (-0.05,-0.03) -- (-0.01,-0.07) -- (0.02,-0.04) -- (0.05,-0.1);}},
  pics/layers/.style={code={\foreach \dy in {-0.07,0,0.07} {\draw[line width=0.5pt, fill=white, line join=round] (0,0.06+\dy) -- (0.13,0+\dy) -- (0,-0.06+\dy) -- (-0.13,0+\dy) -- cycle;}}},
  pics/slices/.style={code={\foreach \i in {0,1,2} {\draw[line width=0.5pt, fill=white, rounded corners=0.5pt] (-0.12+0.04*\i,0.1-0.04*\i) rectangle (0.04+0.04*\i,-0.06-0.04*\i);}}},
}

\tcbuselibrary{skins}

\definecolor{mtblue}{HTML}{2A78D6}
\definecolor{c1}{HTML}{2A78D6}
\definecolor{c2}{HTML}{EB6834}
\definecolor{c3}{HTML}{1BAF7A}
\definecolor{c4}{HTML}{EDA100}
\definecolor{c5}{HTML}{E87BA4}
\definecolor{c6}{HTML}{6250D6}
\definecolor{mtnavy}{HTML}{1C5CAB}
\definecolor{c8}{HTML}{E34948}

\newcommand{\casebad}[1]{\textcolor{c8!85!black}{#1}}
\newcommand{\casegood}[1]{\textcolor{c3!55!black}{#1}}
\newcommand{\caseok}{\textcolor{c3!70!black}{\ensuremath{\checkmark}}}
\newcommand{\caseno}{\textcolor{c8!85!black}{\ensuremath{\times}}}

\IfFileExists{OT1ComicNeue-TLF.fd}{\pdfmapfile{=ComicNeue.map}}{}
\newcommand{\comicfont}{\IfFileExists{OT1ComicNeue-TLF.fd}{\fontfamily{ComicNeue-TLF}\selectfont}{\sffamily}}

\title{MedTrace: Step-Verifiable Data and Reinforcement\\
  Learning for Medical Image Reasoning}
\runningtitle{MedTrace: Step-Verifiable Data and Reinforcement Learning for Medical Image Reasoning}
\newcommand{\equalcontribmark}{\texorpdfstring{\textsuperscript{*}}{}}
\newcommand{\correspondingmark}{\texorpdfstring{\textsuperscript{\textdagger}}{}}
\newcommand{\medtraceauthors}{Yifan Lu\equalcontribmark, Haolin Yang\equalcontribmark,
  Ziyun Zou, Adinath Madhavrao Dukre, Yulong Li, Xiwei Liu, Jianxu Chen, Abhijit Das,
  Youssef Mohamed, Huifa Li, Imran Razzak\correspondingmark}
\author{\medtraceauthors}
\affil{Mohamed bin Zayed University of Artificial Intelligence (MBZUAI)}
\renewcommand{\labwordmark}{%
  \raisebox{-2pt}{\includegraphics[trim=107bp 851bp 107bp 851bp,clip,height=19pt]{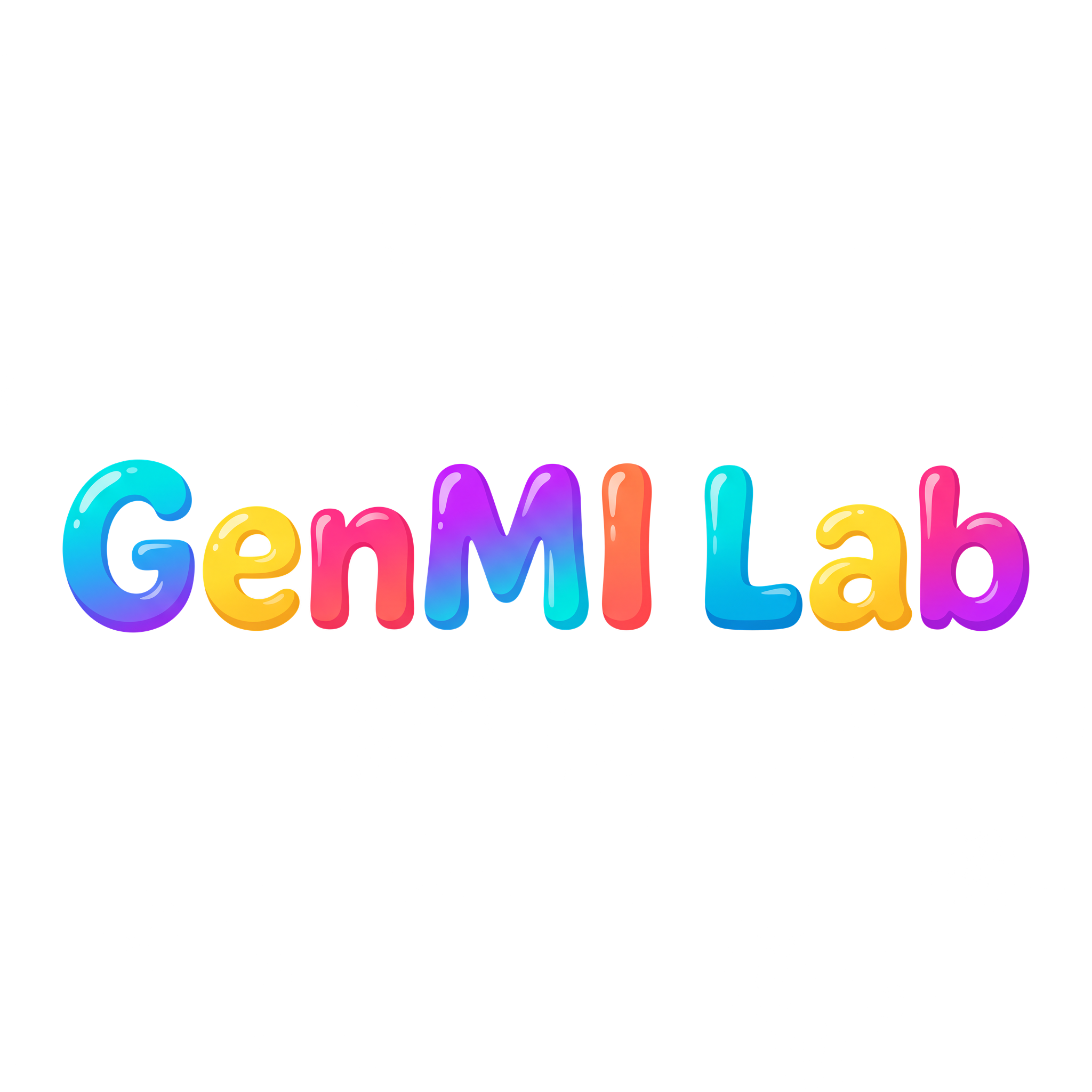}}%
}
\reportdate{\today}
\hypersetup{
  pdftitle={MedTrace: Step-Verifiable Data and Reinforcement Learning for Medical Image Reasoning},
  pdfauthor={\medtraceauthors}
}

\begin{document}

\begin{abstract}
Reinforcement learning with verifiable rewards (RLVR) has advanced medical vision-language models (Med-VLMs), yet outcome-only supervision leaves intermediate visual reasoning unverified. Reliable diagnosis demands a rigorous clinical trajectory before reaching a conclusion; collapsing this multi-step process into a single scalar reward allows correct answers to mask severe visual hallucinations while leaving errors untraceable. In this work, we introduce \textbf{MedTrace}, a family of Med-VLMs built upon Qwen3.5 and trained via step-grounded reinforcement learning. Specifically, we decompose each response into reading steps, from the examination and the findings in each image to the conclusion, verify each step against existing image annotations, and credit the resulting reward only to the step that earned it, turning ordinary annotations into process supervision without reference reasoning traces. Existing annotations, however, are scattered across heterogeneous formats and rarely cover multi-image questions. We therefore construct \textbf{MedTrace-Data}, which unifies them into step-level references and composes multi-image, multi-slice, and knowledge-intensive queries whose references are known by construction. Scaled to 4B and 9B and extended via \textbf{MedTrace-Next} (reasoning-oriented curation and second-stage RL), our models excel across single- and multi-image regimes: \textbf{MedTrace-9B} reaches 62.6\% on MedFrameQA, while \textbf{MedTrace-9B-Next} achieves the highest average across six benchmarks. Under the same Stage~1 data and training budget, MedTrace leads five answer-level and two step-level RL baselines by 1.00 to 3.14 percentage points on the six-benchmark average.

\smallskip
\noindent\makebox[1.6em][l]{\faGlobe}\textbf{Project Website:} \url{https://csyifan.github.io/medtrace/}\\
\makebox[1.6em][l]{\faGithub}\textbf{Code:} \url{https://github.com/csyifan/medtrace}\\
\makebox[1.6em][l]{\raisebox{-0.22ex}{\includegraphics[height=1em]{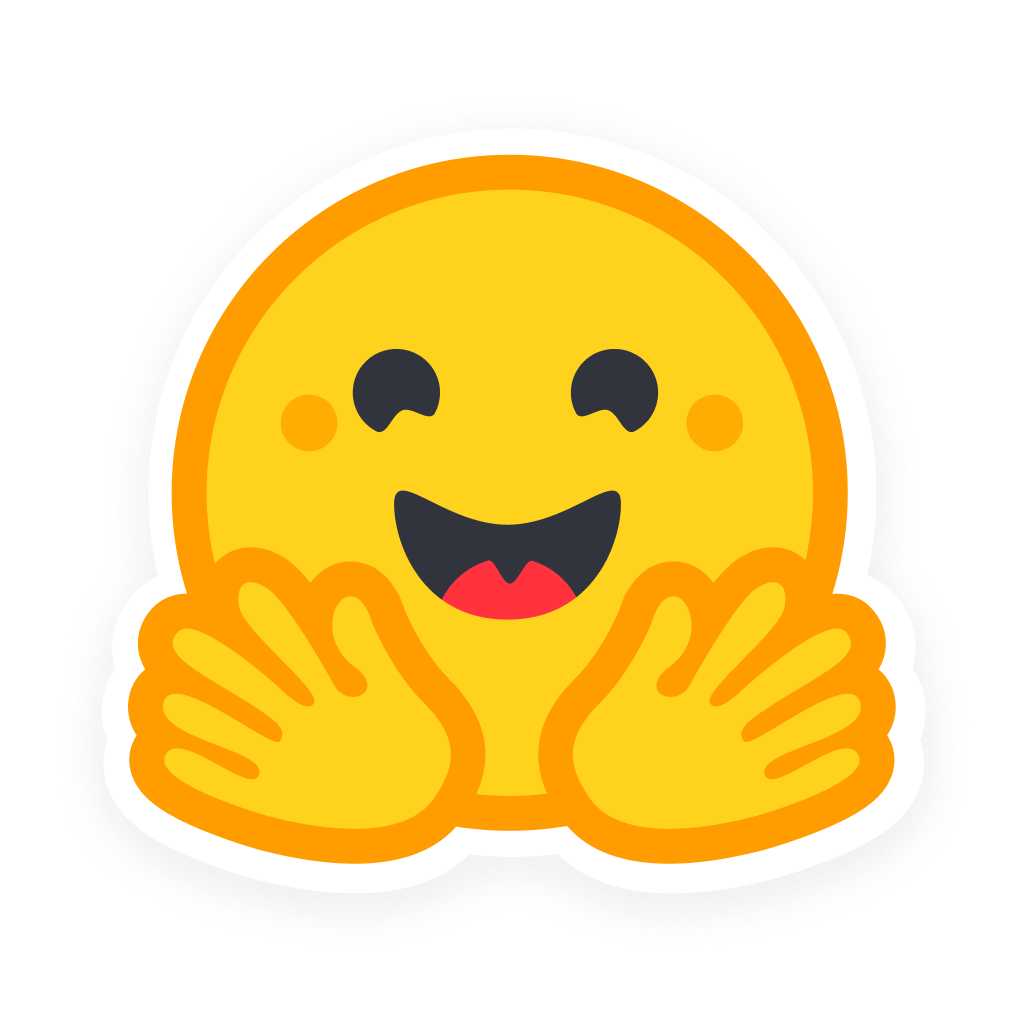}}}%
\textbf{Hugging Face:} \url{https://huggingface.co/collections/lyfcan/medtrace}
\end{abstract}

\maketitle

\enlargethispage{\baselineskip}
\smallskip
\noindent\includegraphics[width=\linewidth]{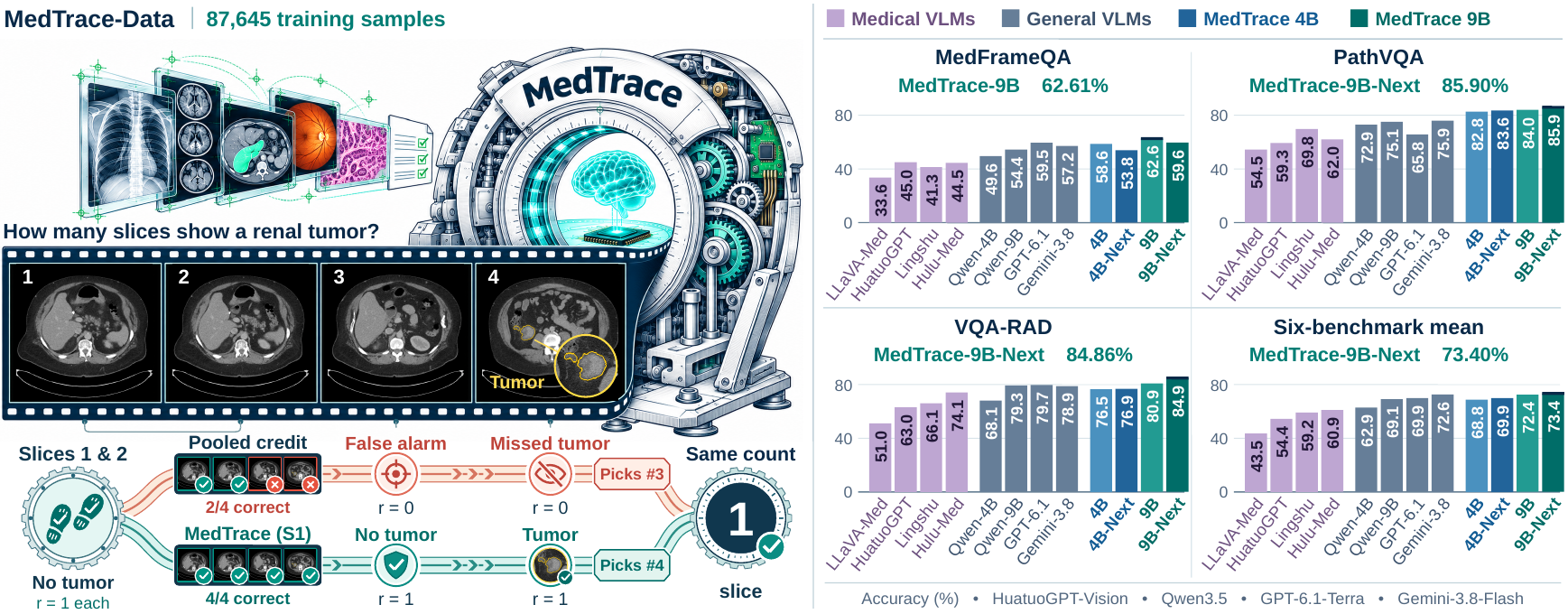}
\par\nobreak
\vbox{%
  \vskip 8pt
  \hrule width \linewidth height 1pt
  \vskip 4pt
  \hbox{\footnotesize\shortstack[l]{%
    \equalcontribmark\,Equal contribution.\\
    \correspondingmark\,Corresponding author: \href{mailto:imran.razzak@mbzuai.ac.ae}{imran.razzak@mbzuai.ac.ae}%
  }}%
}
\newpage

\section{Introduction}
\label{sec:introduction}
Reinforcement learning with verifiable rewards (RLVR) has advanced medical vision-language models (Med-VLMs) \citep{shao2024deepseekmath,lai2025medr1,pan2025medvlmr1,dai2025qoqmed}. These methods sample responses, check the final answer against the ground truth, and reinforce the responses that reach it. This outcome-only supervision leaves the visual reasoning behind each answer unverified.

Reliable diagnosis, however, demands a rigorous clinical trajectory before reaching a conclusion: a reader identifies the examination, interprets each image, and only then integrates these findings into a diagnosis \citep{hartung2020radiology,schwartz2011structured}. A pilot study on Qwen3.5-9B (\cref{app:pilot}) shows that this trajectory often breaks silently: most correct multi-image answers hide a misread image, misreadings pull wrong answers toward the misread option, and reading every image correctly is hard even with two images. Collapsing this multi-step process into a single scalar reward therefore creates a critical vulnerability. Correct answers mask and reinforce the hallucinations behind them, while wrong answers penalize every step alike, hiding which reading actually failed.

Supervising intermediate steps is a natural remedy \citep{lightman2024verify}, but many existing methods rely on learned reward models \citep{yun2025medprm} or reference reasoning traces \citep{jung2026mrpo}, both costly in medicine. Yet medical datasets already annotate individual reading steps: examination metadata gives the modality, image labels give what each image shows, segmentation masks localize findings across slices \citep{antonelli2022medical}, and diagnoses give the conclusion. Each annotation verifies one step of the reading process, so no full reasoning trace is required.

In this work, we introduce \textbf{MedTrace}, a family of Med-VLMs built upon Qwen3.5 \citep{qwen2026qwen35} and trained via \emph{step-grounded reinforcement learning} (\cref{fig:teaser}). Specifically, we decompose each response into reading steps, from the examination and the findings in each image to the conclusion, and verify each step against its image annotation. The resulting reward is credited only to the step that earned it, on top of a response-level outcome reward. Each misread image receives a local penalty even when the final answer is correct. This turns ordinary annotations into process supervision without reference reasoning traces or learned reward models.

\input{figures/teaser}

Existing annotations, however, are scattered across heterogeneous formats and rarely cover multi-image questions. We therefore construct \textbf{MedTrace-Data}, which unifies them into step-level references and composes multi-image, multi-slice, and knowledge-intensive queries whose references are known by construction. Training images that match M3CoTBench or MedFrameQA are removed, and question difficulty is calibrated for reinforcement learning.

We scale MedTrace to 4B and 9B and extend it with \textbf{MedTrace-Next}, which adds reasoning-oriented curation and a second-stage RL. We compare both variants with proprietary, open-source, and medical models on six benchmarks spanning medical reasoning, multi-image understanding, and conventional medical VQA. Our models excel across single- and multi-image regimes. MedTrace-9B reaches 62.6\% on the multi-image benchmark MedFrameQA, the best among all evaluated models, while MedTrace-9B-Next achieves the highest average across the six benchmarks (73.4), ahead of Gemini-3.8-Flash (72.6) and 4.3 points above its base model. In the matched Stage~1 comparison (\cref{sec:exp-rl}), MedTrace leads five answer-level and two step-level RL baselines, improving the six-benchmark average over RLOO by 2.66 percentage points. Without the per-image reward, per-image reading accuracy falls during training even as answer accuracy improves, the failure mode that step-grounded rewards prevent.

Our main contributions are summarized as follows:
\begin{itemize}
\item We develop \textbf{MedTrace}, a family of Med-VLMs at the 4B and 9B scales that read medical images step by step, from the examination and each image to the conclusion.
\item We propose \emph{step-grounded reinforcement learning}, which verifies each reading step against existing image annotations and credits the reward to that step. This turns existing annotations into process supervision without reference reasoning traces or learned reward models.
\item We curate \textbf{MedTrace-Data}, which unifies heterogeneous annotations (metadata, labels, masks, and diagnoses) into step-level references, and composes multi-image, multi-slice, and knowledge-intensive questions whose references are known by construction from the source labels.
\item We analyze training stages, RL algorithms, and reward components, providing a transparent and reproducible recipe for step-level supervision of medical VLMs.
\end{itemize}

\section{Related Work}
\label{sec:related_work}

\noindent\textbf{Medical vision-language models.}
Medical VLMs are typically built by adapting general-purpose VLMs to large-scale medical image--text data. LLaVA-Med~\citep{li2023llavamed} and HuatuoGPT-Vision~\citep{chen2024huatuogptvision} established this recipe, and recent model families such as MedGemma~\citep{sellergren2025medgemma}, Lingshu~\citep{lasa2025lingshu}, Hulu-Med~\citep{jiang2025hulumed}, and MedMO~\citep{deria2026medmo} extend it to broader modalities, data scales, and model sizes. However, these models are trained and evaluated mainly on the final answer or report. MedTrace is instead trained to verify and get each intermediate reading step right, including every image in multi-image and multi-slice examinations.

\noindent\textbf{Reinforcement learning for VLMs.}
RLVR has become a standard post-training paradigm. General algorithms such as GRPO~\citep{shao2024deepseekmath}, Dr.~GRPO~\citep{liu2025drgrpo}, RLOO~\citep{ahmadian2024back}, DAPO~\citep{yu2025dapo}, and GSPO~\citep{zheng2025gspo} are commonly used with a single outcome reward per response. Medical variants follow this design. Med-R1~\citep{lai2025medr1} and MedVLM-R1~\citep{pan2025medvlmr1} reward only the final answer, while QoQ-Med~\citep{dai2025qoqmed} reweights outcome rewards across clinical domains. Process supervision instead scores intermediate steps, typically relying on learned process reward models~\citep{lightman2024verify}, retrieved clinical guidelines (Med-PRM~\citep{yun2025medprm}), self-consistency without step-level ground truth (MCR~\citep{jiang2026mcr}), reference reasoning traces (MRPO~\citep{jung2026mrpo}), or rubrics scored at individual steps (SRaR~\citep{xie2026srar}). Closest to our work, Perception-R1~\citep{xiao2026perceptionr1} rewards visual perception using annotations extracted from reasoning trajectories, and SPO~\citep{guo2025spo} estimates segment-level credit via Monte Carlo rollouts. Step-grounded RL differs in both the supervision signal and its routing. Each reading step is verified directly against image annotations already present in the source data, so no reference traces, reward model, or nested Monte Carlo rollouts are needed, and its reward is credited strictly to the segment that produced it.

\noindent\textbf{Medical multimodal training data.}
Medical training corpora have grown mainly in scale. PubMedVision~\citep{chen2024huatuogptvision} and MedTrinity-25M~\citep{xie2025medtrinity} provide millions of image--text pairs with generated captions, while PMC-VQA~\citep{zhang2023pmcvqa}, OmniMedVQA~\citep{hu2024omnimedvqa}, SLAKE~\citep{liu2021slake}, PathVQA~\citep{he2020pathvqa}, and VQA-RAD~\citep{lau2018vqarad} offer question--answer pairs focused predominantly on single images. Even when multi-image or volumetric contexts are considered, existing datasets generally supervise only the final answer or report and store annotations in incompatible, dataset-specific formats. MedTrace-Data unifies these heterogeneous annotations into standardized step-level references and composes multi-image, multi-slice, and knowledge-intensive queries whose step references are known by construction.

\section{Method}
\label{sec:method}
\begin{figure}[!htbp]
\centering
\includegraphics[width=\textwidth,page=1]{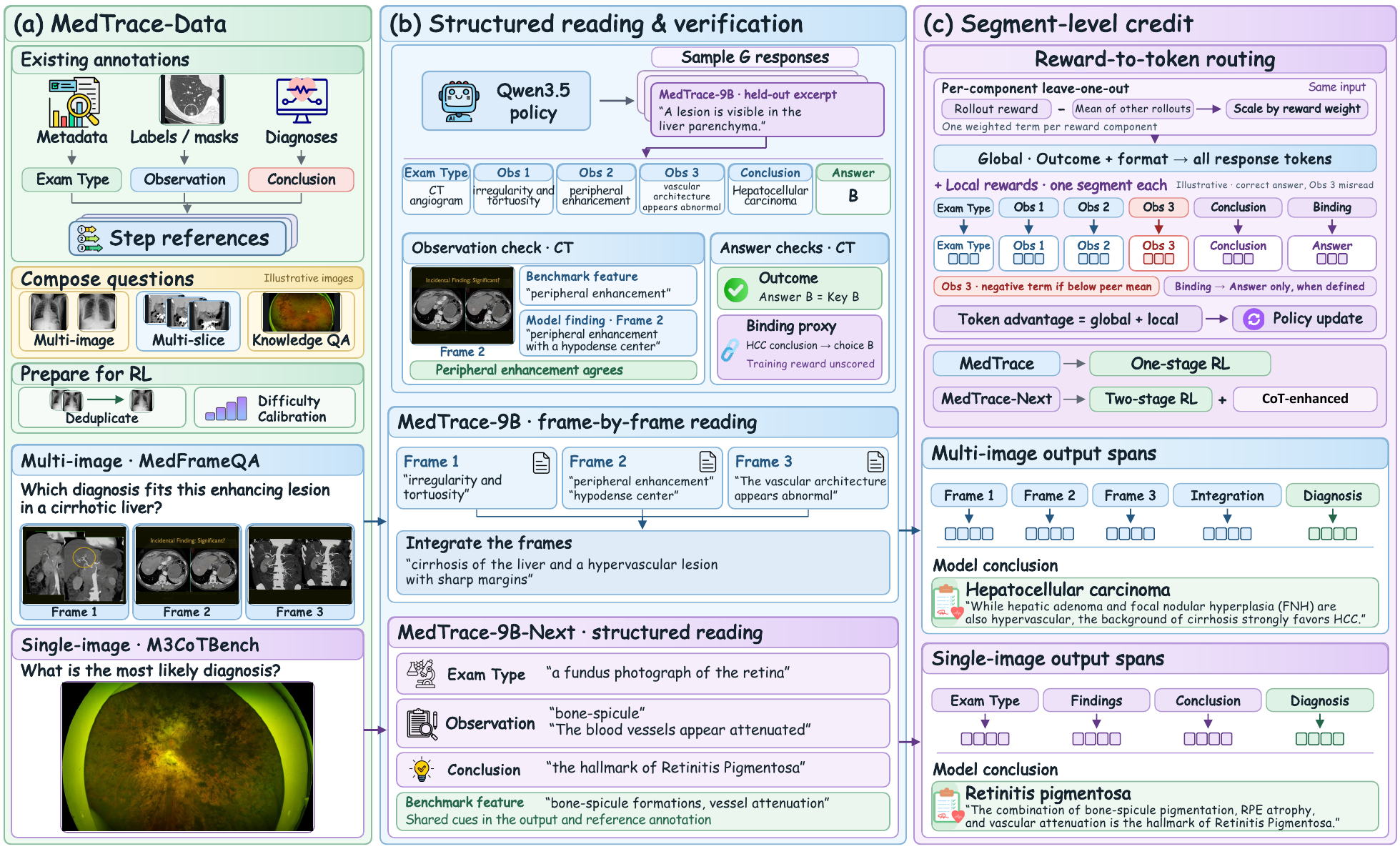}
\caption{\textbf{Overview of MedTrace.} (a) MedTrace-Data turns existing annotations (metadata, labels and masks, and diagnoses) into step references, composes multi-image, multi-slice, and knowledge-grounded questions, and prepares them for RL by deduplication and difficulty calibration. (b) The policy samples $G$ structured responses with separate segments for the examination, each image, the conclusion, and the answer. Each observation is checked against its reference, and the answer receives the outcome and binding checks, shown here on a held-out MedFrameQA case. (c) Leave-one-out baselines turn each reward into an advantage. Outcome and format advantages reach all tokens, while each local reward is credited only to its own segment, so a misread image (Obs~3) receives a negative term even when the answer is correct. MedTrace is trained in one stage, and MedTrace-Next in two stages on the CoT-enhanced recipe. The lower rows show responses of MedTrace-9B on MedFrameQA and MedTrace-9B-Next on M3CoTBench with their output spans.}
\label{fig:method}
\end{figure}

The overall methodology is provided in \cref{fig:method}. Starting from Qwen3.5, our approach consists of three components: (1) \emph{structured reading}, which separates each response into the examination, per-image findings, the conclusion, and the answer (\cref{sec:structured-reading}); (2) \emph{step-grounded rewards}, which verify each step against its annotation in MedTrace-Data (\cref{sec:step-rewards}); and (3) \emph{segment-level credit assignment}, which credits each reward only to the step that earned it, alongside the outcome reward (\cref{sec:segment-credit}). The subsections below detail each component, the optimization (\cref{sec:optimization}), and the training pipeline that yields the two variants (\cref{sec:pipeline}).

% MedTrace overview (Figure 2).

\subsection{Structured Reading}
\label{sec:structured-reading}
A step can be verified only if we know which text makes which claim. Following the structure of clinical image interpretation, in which findings are described before they are synthesized into an impression \citep{hartung2020radiology,schwartz2011structured}, we ask the policy to separate its reading into segments.

Given $K$ images $I=\{I_1,\ldots,I_K\}$ and a question $q$, the policy $\pi_\theta(\cdot\mid I,q)$ generates
\begin{equation}
y = \left(y_{\mathrm{mod}},\, y_{\mathrm{obs}_1},\ldots,y_{\mathrm{obs}_K},\, y_{\mathrm{con}},\, y_{\mathrm{ana}},\, y_{\mathrm{ans}}\right),
\label{eq:response}
\end{equation}
where $y_{\mathrm{mod}}$ names the examination, $y_{\mathrm{obs}_k}$ describes image $I_k$, $y_{\mathrm{con}}$ states the conclusion, $y_{\mathrm{ana}}$ holds optional analysis, and $y_{\mathrm{ans}}$ gives the answer. Explicit delimiters mark each segment, so every token belongs to exactly one segment. We call $\mathcal{S}=\{\mathrm{mod},\mathrm{obs}_1,\ldots,\mathrm{obs}_K,\mathrm{con}\}$ the reading steps. Each step $s\in\mathcal{S}$ has a reference $g_s$ and a mask $m_s\in\{0,1\}$ indicating whether the annotation provides it.

\subsection{Step-Grounded Rewards}
\label{sec:step-rewards}
Each reading step $s\in\mathcal{S}$ receives the reward
\begin{equation}
r_s = m_s\operatorname{Score}_s(y_s, g_s),
\label{eq:step-reward}
\end{equation}
where $\operatorname{Score}_s\in[0,1]$ checks only the property the annotation supports; a disease label, for instance, verifies whether an observation names that disease, not every detail of the description. Beyond the reading steps, we further define binding, outcome, and format rewards for each response:
\begin{itemize}
\item \textbf{Examination} ($r_{\mathrm{mod}}$) compares $y_{\mathrm{mod}}$ with the examination metadata after normalizing modality names.
\item \textbf{Observation} ($r_{\mathrm{obs}_k}$) compares $y_{\mathrm{obs}_k}$ with the label of image $I_k$, taken from the source image of a composed question or derived from a segmentation mask. Per-image scores separate correct from misread readings.
\item \textbf{Conclusion} ($r_{\mathrm{con}}$) compares $y_{\mathrm{con}}$ with the diagnostic, grading, or knowledge-grounded image label.
\item \textbf{Binding} ($r_{\mathrm{bind}}$) checks that $y_{\mathrm{ans}}$ agrees with the option implied by the model's own readings, defined only when the readings uniquely determine an option (\eg, which image shows a finding or how many images show it).
\item \textbf{Outcome and format} ($r_{\mathrm{ans}}$, $r_{\mathrm{fmt}}$) score $y_{\mathrm{ans}}$ against the ground truth and check the structured format.
\end{itemize}
Each score uses deterministic matching first and falls back to a text-only judge that compares the statement with the reference text without seeing the image and rejects vague statements it would also accept for a distractor. \Cref{app:reward} details the judge, reward weights, and handling of missing segments.

\subsection{Segment-Level Credit Assignment}
\label{sec:segment-credit}
Summing all rewards into one scalar would again hide which segment earned which reward. We instead credit each local reward to the tokens of its own segment.

For each input, we sample $G$ responses $\{y_i\}_{i=1}^{G}$. Let $r_{i,c}$ be the reward of component $c$ in response $i$, where $c$ ranges over the local components $\mathcal{C}=\mathcal{S}\cup\{\mathrm{bind}\}$ and the global components $\{\mathrm{ans},\mathrm{fmt}\}$. Each component uses a leave-one-out baseline \citep{ahmadian2024back}
\begin{equation}
\bar r_{-i,c}=\frac{1}{G-1}\sum_{j\ne i} r_{j,c}.
\label{eq:loo}
\end{equation}
Let $\mathcal{T}_{i,c}$ be the tokens of the segment that component $c\in\mathcal{C}$ scores in response $i$, with binding assigned to the answer segment. The advantage of token $t$ is
\begin{equation}
\begin{split}
A_{i,t}=&\sum_{c\in\{\mathrm{ans},\mathrm{fmt}\}}\lambda_c\left(r_{i,c}-\bar r_{-i,c}\right)\\
&+\sum_{c\in\mathcal{C}}\mathbf{1}\!\left[t\in\mathcal{T}_{i,c}\right]\lambda_c\left(r_{i,c}-\bar r_{-i,c}\right),
\end{split}
\label{eq:token-advantage}
\end{equation}
where $\lambda_c$ weights component $c$. The first term carries the outcome and format rewards to every token; the second routes each local reward to its own segment. Crediting binding only to the answer trains the answer to follow the readings, never the readings to follow the answer. For a correct two-image answer with the second image misread, both observation segments share the positive outcome signal, but only the second receives a negative observation term, a distinction outcome-only rewards cannot make.

\subsection{Optimization}
\label{sec:optimization}
We optimize the policy with a clipped surrogate objective over the token-level advantages, regularized toward the initial policy $\pi_{\mathrm{ref}}$:
\begin{equation}
\begin{split}
\mathcal{L}(\theta)=&-\mathbb{E}_{i,t}\Big[\min\big(\rho_{i,t}A_{i,t},\,\tilde\rho_{i,t}A_{i,t}\big)\Big]\\
&+\beta\,\mathbb{D}_{\mathrm{KL}}\!\left(\pi_\theta\,\|\,\pi_{\mathrm{ref}}\right),
\end{split}
\label{eq:objective}
\end{equation}
where $\rho_{i,t}$ is the probability ratio between the current and sampling policies, $\tilde\rho_{i,t}=\operatorname{clip}(\rho_{i,t},1-\epsilon_{\mathrm{low}},1+\epsilon_{\mathrm{high}})$, and $\epsilon_{\mathrm{low}}<\epsilon_{\mathrm{high}}$ follows the asymmetric clipping of DAPO \citep{yu2025dapo}. We use $\epsilon_{\mathrm{low}}=0.2$, $\epsilon_{\mathrm{high}}=0.28$, and the low-variance KL estimator inside the loss with $\beta=0.001$. Before the update, all token advantages in a batch are divided by their common standard deviation, which rescales but never flips them. Other hyperparameters are given in \cref{sec:exp-setup}.

\subsection{Training Pipeline}
\label{sec:pipeline}
Both variants start from Qwen3.5 and share the rewards and credit assignment above; they differ in data and schedule (\cref{sec:dataset}). \textbf{MedTrace} is trained in a single stage on the General recipe, which favors broad coverage of single-image sources. \textbf{MedTrace-Next} is trained in two stages on the CoT-enhanced recipe. Stage~1 applies step-grounded RL to its core of 33,078 questions, of which 41.0\% are multi-image and 13.6\% are knowledge-grounded. Stage~2 continues from Stage~1 with a reset optimizer and half the learning rate, and adds two targeted sets to the Stage~1 data: 4,000 short-answer questions, a format absent from Stage~1, and 2,000 replayed three-image questions that strengthen multi-image reading. In Stage~2, multi-select answers are scored by set F1 instead of exact match and short answers by token F1, so partially correct answers receive graded credit. All other rewards and the credit assignment are unchanged.

\section{MedTrace-Data}
\label{sec:dataset}

% MedTrace-Data composition.
\begin{wrapfigure}{r}{0.49\textwidth}
\centering
\captionsetup{justification=raggedright}
\resizebox{\linewidth}{!}{%
\begin{tikzpicture}
\fill[c1, draw=white, line width=1.4pt] (90.000:1.22) arc (90.000:-135.566:1.22) -- (-135.566:2.12) arc (-135.566:90.000:2.12) -- cycle;
\node[font=\fontsize{7}{8.2}\selectfont\bfseries, text=white, rotate=427.22, align=center, inner sep=0pt] at (-22.783:1.670) {Single-image};
\fill[c1!20, draw=white, line width=1.4pt] (90.000:2.12) arc (90.000:13.999:2.12) -- (13.999:3.38) arc (13.999:90.000:3.38) -- cycle;
\node[font=\fontsize{6.2}{7.4}\selectfont, text=black!78, rotate=-38.00, align=center, inner sep=0pt] at (52.000:2.750) {PMC-VQA\\\textbf{18,503}};
\fill[c1!20, draw=white, line width=1.4pt] (13.999:2.12) arc (13.999:-99.297:2.12) -- (-99.297:3.38) arc (-99.297:13.999:3.38) -- cycle;
\node[font=\fontsize{6.2}{7.4}\selectfont, text=black!78, rotate=317.35, align=center, inner sep=0pt] at (-42.649:2.750) {OmniMedVQA\\\textbf{27,583}};
\fill[c1!20, draw=white, line width=1.4pt] (-99.297:2.12) arc (-99.297:-131.262:2.12) -- (-131.262:3.38) arc (-131.262:-99.297:3.38) -- cycle;
\node[font=\fontsize{6.2}{7.4}\selectfont, text=black!78, rotate=334.72, align=center, inner sep=0pt] at (-115.279:2.750) {PathVQA\\\textbf{7,782}};
\fill[c1!20, draw=white, line width=1.4pt] (-131.262:2.12) arc (-131.262:-135.566:2.12) -- (-135.566:3.38) arc (-135.566:-131.262:3.38) -- cycle;
\draw[black!40, line width=0.5pt] (-2.289,-2.419) -- (-2.563,-2.709) -- (-2.813,-2.709);
\node[font=\fontsize{6.2}{7.4}\selectfont, text=black!78, anchor=east, inner sep=1pt, align=right] at (-2.833,-2.709) {SLAKE/RAD\\\textbf{1,048}};
\fill[c2, draw=white, line width=1.4pt] (-135.566:1.22) arc (-135.566:-204.921:1.22) -- (-204.921:2.12) arc (-204.921:-135.566:2.12) -- cycle;
\node[font=\fontsize{7}{8.2}\selectfont\bfseries, text=white, rotate=279.76, align=center, inner sep=0pt] at (-170.244:1.670) {Multi-image};
\fill[c2!20, draw=white, line width=1.4pt] (-135.566:2.12) arc (-135.566:-204.921:2.12) -- (-204.921:3.38) arc (-204.921:-135.566:3.38) -- cycle;
\node[font=\fontsize{6.2}{7.4}\selectfont, text=black!78, rotate=369.76, align=center, inner sep=0pt] at (-170.244:2.750) {5 templates\\\textbf{16,885}};
\fill[c3, draw=white, line width=1.4pt] (-204.921:1.22) arc (-204.921:-230.893:1.22) -- (-230.893:2.12) arc (-230.893:-204.921:2.12) -- cycle;
\fill[c3!20, draw=white, line width=1.4pt] (-204.921:2.12) arc (-204.921:-230.893:2.12) -- (-230.893:3.38) arc (-230.893:-204.921:3.38) -- cycle;
\node[font=\fontsize{6.2}{7.4}\selectfont, text=black!78, rotate=322.09, align=center, inner sep=0pt] at (-217.907:2.750) {Knowledge\\\textbf{6,323}};
\fill[c4, draw=white, line width=1.4pt] (-230.893:1.22) arc (-230.893:-247.323:1.22) -- (-247.323:2.12) arc (-247.323:-230.893:2.12) -- cycle;
\fill[c4!20, draw=white, line width=1.4pt] (-230.893:2.12) arc (-230.893:-247.323:2.12) -- (-247.323:3.38) arc (-247.323:-230.893:3.38) -- cycle;
\node[font=\fontsize{6.2}{7.4}\selectfont, text=black!78, rotate=300.89, align=center, inner sep=0pt] at (-239.108:2.750) {Short answer\\\textbf{4,000}};
\fill[c5, draw=white, line width=1.4pt] (-247.323:1.22) arc (-247.323:-261.785:1.22) -- (-261.785:2.12) arc (-261.785:-247.323:2.12) -- cycle;
\fill[c5!20, draw=white, line width=1.4pt] (-247.323:2.12) arc (-247.323:-261.785:2.12) -- (-261.785:3.38) arc (-261.785:-247.323:3.38) -- cycle;
\node[font=\fontsize{6.2}{7.4}\selectfont, text=black!78, rotate=285.45, align=center, inner sep=0pt] at (-254.554:2.750) {MSD slices\\\textbf{3,521}};
\fill[c6, draw=white, line width=1.4pt] (-261.785:1.22) arc (-261.785:-270.000:1.22) -- (-270.000:2.12) arc (-270.000:-261.785:2.12) -- cycle;
\fill[c6!20, draw=white, line width=1.4pt] (-261.785:2.12) arc (-261.785:-270.000:2.12) -- (-270.000:3.38) arc (-270.000:-261.785:3.38) -- cycle;
\node[font=\fontsize{6.2}{7.4}\selectfont, text=black!78, rotate=274.11, align=center, inner sep=0pt] at (-265.893:2.750) {Replay\\\textbf{2,000}};
\fill[white] (0,0) circle (1.2);
\draw[mtnavy!30, line width=0.9pt] (0,0) circle (1.1199999999999999);
\node at (0,0.2) {\fontsize{8.4}{9.6}\selectfont\bfseries MedTrace-Data};
\node[text=mtnavy] at (0,-0.24) {\fontsize{10.5}{11.7}\selectfont\bfseries 87,645};
\end{tikzpicture}}
\caption{\textbf{Composition of MedTrace-Data.} 87,645 training entries of the General (48,567) and CoT-enhanced (39,078) recipes by question family (inner) and source (outer).}
\label{fig:dataset}
\end{wrapfigure}
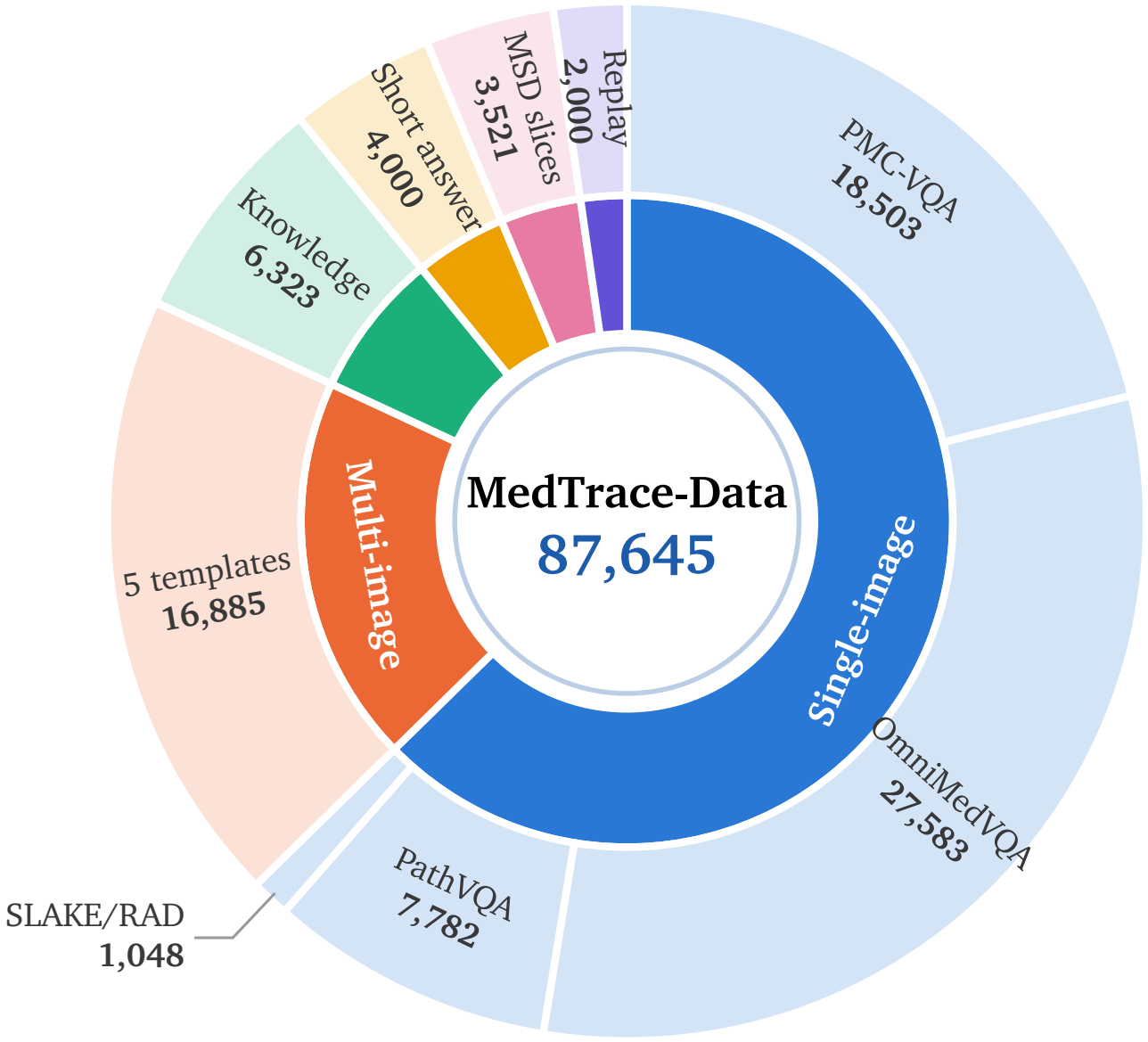

Open-source medical data rarely provide references for intermediate reading steps. We therefore build a pipeline that converts existing annotations into step-level references and prepares them for reinforcement learning. It first maps heterogeneous annotations into a unified schema with one reference per reading step: examination metadata provides the examination reference, image labels and segmentation masks provide per-image observation references, and diagnoses provide the conclusion reference; steps without a reference are left unscored rather than penalized. Combined with cleaned open-source VQA data, the pipeline yields \textbf{MedTrace-Data}. \cref{fig:dataset} shows its composition, and \cref{app:data} gives further details.

\noindent\textbf{Reference-grounded question construction.}
On this schema, we construct questions whose step references are known by construction. \emph{Multi-image} questions compose two to five labeled images under five templates, so each image carries its own observation reference. \emph{Multi-slice} questions are derived from the 3D masks of the Medical Segmentation Decathlon~\citep{antonelli2022medical}; lesion presence, the largest-lesion slice, the MRI sequence, and the lesion-slice count follow directly from the masks. \emph{Knowledge-grounded} questions are written by a text-only LLM from an image label and a fact from MedQA~\citep{jin2021medqa}, MedMCQA~\citep{pal2022medmcqa}, or PubMedQA~\citep{jin2019pubmedqa}, and paired with real images of that label, which serves as the conclusion reference. Dropping the options of multiple-choice questions yields short-answer ones.

\noindent\textbf{Benchmark isolation and difficulty calibration.}
We then prepare the questions for reinforcement learning. To prevent benchmark leakage, we remove training images that match M3CoTBench or MedFrameQA under perceptual hashing, discarding 1,350 questions (566 images) from the General recipe and 1,600 questions (833 images) from the CoT-enhanced recipe, and split the data by near-duplicate groups. To keep the reward informative, we retain questions on which the base model succeeds in 1/8 to 3/4 of eight samples, together with always-failed questions whose step rewards still vary. In the General recipe, 12,405 questions (25.5\%) are retained only because their step rewards vary; an outcome-only reward provides no signal on them.

\noindent\textbf{Training recipes.}
Combining these questions with single-image data from PMC-VQA~\citep{zhang2023pmcvqa}, OmniMedVQA~\citep{hu2024omnimedvqa}, PathVQA~\citep{he2020pathvqa}, SLAKE~\citep{liu2021slake}, and VQA-RAD~\citep{lau2018vqarad}, we form two recipes with 87,645 entries in total. The \emph{General} recipe (48,567 entries, 17\% multi-image) favors coverage and trains MedTrace-4B/9B. The \emph{CoT-enhanced} recipe (39,078 entries, 41.8\% multi-image) emphasizes multi-image, knowledge-grounded, and short-answer questions and trains the Next models.

\section{Experiments}
\label{sec:experiments}

\subsection{Experimental Setup}
\label{sec:exp-setup}

\noindent\textbf{Benchmarks.}
We evaluate the MedTrace family on three core capabilities of medical image interpretation. M3CoTBench~\citep{jiang2026m3cotbench} measures reasoning-step F1 and answer accuracy under direct and step-by-step prompting. MedFrameQA~\citep{yu2026medframeqa} measures multi-image understanding with 2,851 questions over two to five frames per case. For conventional medical visual question answering (VQA), we report accuracy on the official test splits of PMC-VQA~\citep{zhang2023pmcvqa}, SLAKE~\citep{liu2021slake}, PathVQA~\citep{he2020pathvqa}, and VQA-RAD~\citep{lau2018vqarad}. \Cref{app:metrics} details the evaluation protocols.

\noindent\textbf{Baselines.}
We consider three groups of models: proprietary models, open-source general-purpose models, and specialized medical models. \emph{Proprietary}: GPT-6.1-Terra, Gemini-3.8-Flash, Claude-Sonnet-5.5, and DeepSeek-V4.1-Flash. \emph{Open-source}: InternVL3.5-8B~\citep{wang2025internvl35}, LLaVA-CoT-11B~\citep{xu2025llavacot}, Qwen3-VL-8B-Instruct and -Thinking~\citep{bai2025qwen3vl}, and our base models Qwen3.5-4B and Qwen3.5-9B~\citep{qwen2026qwen35}. \emph{Medical}: LLaVA-Med-7B~\citep{li2023llavamed}, HuatuoGPT-Vision-7B~\citep{chen2024huatuogptvision}, Lingshu-7B~\citep{lasa2025lingshu}, and Hulu-Med-7B~\citep{jiang2025hulumed}.

\noindent\textbf{Implementation details.}
MedTrace-4B/9B train on the General recipe for 150 steps at a learning rate of $1\times10^{-6}$. MedTrace-4B/9B-Next train for the same number of steps at the same learning rate on the CoT-enhanced recipe, then continue for 70 steps at $5\times10^{-7}$ on targeted data (\cref{sec:pipeline}). All models keep the base architecture and are trained with full-parameter RL in verl~\citep{sheng2025hybridflow} on 16 A100 GPUs with 16 responses per prompt and thinking mode off.

%% ---------------------------------------------------------------------------
\subsection{Comparison with State-of-the-Art Models}
\label{sec:exp-main}

\begin{table}[!htbp]
\centering
\small
\setlength{\tabcolsep}{3.7pt}
\caption{Comparison with state-of-the-art models. M3CoTBench follows the official protocol: F1 measures the quality of reasoning steps, and Acc$_\text{dir}$ and Acc$_\text{step}$ are answer accuracy (\%) with direct and step-by-step answering. MedFrameQA and the official test splits report accuracy (\%). Bold and underline denote the best and second-best results among non-proprietary models. $^\dagger$Claude-Sonnet-5.5 declined part of the M3CoTBench reasoning-step evaluation for safety reasons, so only its Acc$_\text{dir}$ is reported.}
\label{tab:main}
\adjustbox{max width=\linewidth}{%
\begin{tabular}{l ccc c cccc c}
\toprule
\multirow{2}{*}{\textbf{Model}} & \multicolumn{3}{c}{\textbf{M3CoTBench}} & \multirow{2}{*}{\textbf{MedFrameQA}} & \multirow{2}{*}{\textbf{PMC-VQA}} & \multirow{2}{*}{\textbf{SLAKE}} & \multirow{2}{*}{\textbf{PathVQA}} & \multirow{2}{*}{\textbf{VQA-RAD}} & \multirow{2}{*}{\textbf{Avg.}} \\
\cmidrule(lr){2-4}
& \textbf{F1} & \textbf{Acc$_\text{dir}$} & \textbf{Acc$_\text{step}$} & & & & & & \\
\midrule
\grouprow{10}{Proprietary models}
GPT-6.1-Terra & 59.88 & 59.36 & 61.54 & 59.52 & 67.90 & 87.32 & 65.76 & 79.68 & 69.92 \\
Gemini-3.8-Flash & 74.69 & 66.48 & 69.76 & 57.17 & 68.00 & 89.30 & 75.94 & 78.88 & 72.63 \\
Claude-Sonnet-5.5 & $-^\dagger$ & 58.40 & $-^\dagger$ & 53.21 & 54.95 & 69.30 & 59.85 & 58.17 & 58.98 \\
DeepSeek-V4.1-Flash & 66.87 & 56.77 & 58.97 & 57.98 & 64.60 & 80.85 & 68.74 & 78.09 & 67.84 \\
\midrule
\grouprow{10}{Open-source general-purpose models}
InternVL3.5-8B & 56.48 & 56.81 & 53.61 & 49.70 & 57.75 & 81.97 & 65.82 & 72.51 & 64.09 \\
LLaVA-CoT-11B & 49.80 & 40.08 & 36.75 & 39.32 & 43.95 & 58.87 & 52.59 & 53.39 & 48.03 \\
Qwen3-VL-8B-Instruct & 55.17 & 51.30 & 46.62 & 43.98 & 51.65 & 76.62 & 62.37 & 72.91 & 59.81 \\
Qwen3-VL-8B-Thinking & 59.87 & 48.33 & 52.83 & 43.91 & 51.45 & 74.65 & 57.79 & 70.92 & 57.84 \\
Qwen3.5-4B & 66.72 & 53.89 & 55.28 & 49.56 & 53.15 & 79.72 & 72.93 & 68.13 & 62.90 \\
Qwen3.5-9B & 66.31 & 57.92 & 56.26 & 54.44 & 61.80 & 85.91 & 75.10 & 79.28 & 69.08 \\
\midrule
\grouprow{10}{Medical models}
LLaVA-Med-7B & 30.51 & 29.38 & 29.29 & 33.64 & 30.35 & 62.25 & 54.46 & 51.00 & 43.51 \\
HuatuoGPT-Vision-7B & 49.45 & 41.89 & 34.94 & 44.97 & 47.30 & 69.86 & 59.28 & 62.95 & 54.38 \\
Lingshu-7B & 57.57 & 50.00 & 42.08 & 41.28 & 54.35 & 73.52 & 69.75 & 66.14 & 59.17 \\
Hulu-Med-7B & 52.36 & 57.00 & 46.62 & 44.51 & 55.65 & 72.39 & 61.99 & 74.10 & 60.94 \\
\midrule
\grouprow{10}{MedTrace family}
\rowcolor{oursblue} MedTrace-4B & 64.64 & 50.95 & 55.75 & 58.61 & 59.20 & 84.51 & 82.75 & 76.49 & 68.75 \\
\rowcolor{oursblue} MedTrace-4B-Next & \best{68.10} & 56.54 & \second{58.11} & 53.84 & \second{62.60} & \second{86.20} & 83.55 & 76.89 & 69.94 \\
\rowcolor{oursblue} MedTrace-9B & 65.36 & \best{59.69} & 57.32 & \best{62.61} & 61.15 & 85.92 & \second{84.00} & \second{80.88} & \second{72.38} \\
\rowcolor{oursblue} MedTrace-9B-Next & \second{67.67} & \second{59.41} & \best{59.50} & \second{59.56} & \best{64.20} & \best{86.48} & \best{85.90} & \best{84.86} & \best{73.40} \\
\bottomrule
\end{tabular}%
}
\end{table}

\noindent\textbf{Main results.}
As shown in \cref{tab:main}, MedTrace-9B-Next obtains the highest average (73.40), ahead of Gemini-3.8-Flash (72.63) and GPT-6.1-Terra (69.92), and the best PathVQA and VQA-RAD accuracy of all models. MedTrace-9B is the best model on multi-image MedFrameQA (62.61 vs.\ 59.52 for GPT-6.1-Terra). Gemini-3.8-Flash leads on M3CoTBench, PMC-VQA, and SLAKE; among non-proprietary models, the MedTrace family is best on all three M3CoTBench metrics. Relative to Qwen3.5-9B, MedTrace-9B-Next improves every benchmark (+4.33 on average), most on PathVQA (+10.8), VQA-RAD (+5.6), and MedFrameQA (+5.1). The two recipes trade off answers and steps: the General recipe yields the best answers on MedFrameQA but a lower F1 than the base model, whereas the CoT-enhanced recipe also improves the reasoning steps (F1 66.31 $\rightarrow$ 67.67).

\noindent\textbf{Model family.}
The gains are larger at 4B: MedTrace-4B and -4B-Next improve the average of Qwen3.5-4B by 5.85 and 7.04 points (vs.\ 3.30 and 4.33 at 9B), and MedTrace-4B-Next reaches the highest F1 among non-proprietary models (68.10). Both recipes show the same answer--step trade-off at both scales, which suggests that it stems from the data rather than from model size.

%% ---------------------------------------------------------------------------
\subsection{Stage-wise Training Performance}
\label{sec:exp-stages}

\begin{figure}[!hbp]
\centering
\begin{tikzpicture}[x=1cm, y=1cm, line cap=round, line join=round, font=\comicfont]
\tikzset{stname/.style={font=\comicfont\fontsize{7}{8}\selectfont, text=black!88},stgroup/.style={font=\comicfont\fontsize{6}{7}\selectfont, text=black!50},stval/.style={font=\comicfont\fontsize{6}{7}\selectfont},stleg/.style={font=\comicfont\fontsize{6.5}{7.5}\selectfont, text=black!85, anchor=west, inner sep=0pt}}
% ---- grid
\fill[black!2] (0,2.05) -- (1.45,1.45) -- (2.05,0) -- (1.45,-1.45) -- (0,-2.05) -- (-1.45,-1.45) -- (-2.05,0) -- (-1.45,1.45) -- cycle;
\draw[black!14, line width=0.4pt] (0,0.512) -- (0.362,0.362) -- (0.512,0) -- (0.362,-0.362) -- (0,-0.512) -- (-0.362,-0.362) -- (-0.512,0) -- (-0.362,0.362) -- cycle;
\draw[black!14, line width=0.4pt] (0,1.025) -- (0.725,0.725) -- (1.025,0) -- (0.725,-0.725) -- (0,-1.025) -- (-0.725,-0.725) -- (-1.025,0) -- (-0.725,0.725) -- cycle;
\draw[black!14, line width=0.4pt] (0,1.537) -- (1.087,1.087) -- (1.537,0) -- (1.087,-1.087) -- (0,-1.537) -- (-1.087,-1.087) -- (-1.537,0) -- (-1.087,1.087) -- cycle;
\draw[black!28, line width=0.5pt] (0,2.05) -- (1.45,1.45) -- (2.05,0) -- (1.45,-1.45) -- (0,-2.05) -- (-1.45,-1.45) -- (-2.05,0) -- (-1.45,1.45) -- cycle;
\draw[black!14, line width=0.4pt] (0,0) -- (0,2.05);
\draw[black!14, line width=0.4pt] (0,0) -- (1.45,1.45);
\draw[black!14, line width=0.4pt] (0,0) -- (2.05,0);
\draw[black!14, line width=0.4pt] (0,0) -- (1.45,-1.45);
\draw[black!14, line width=0.4pt] (0,0) -- (0,-2.05);
\draw[black!14, line width=0.4pt] (0,0) -- (-1.45,-1.45);
\draw[black!14, line width=0.4pt] (0,0) -- (-2.05,0);
\draw[black!14, line width=0.4pt] (0,0) -- (-1.45,1.45);
\fill[c2, fill opacity=0.08] (0,0.703) -- (0.497,0.497) -- (0.703,0) -- (0.497,-0.497) -- (0,-0.703) -- (-0.497,-0.497) -- (-0.703,0) -- (-0.497,0.497) -- cycle;
\fill[mtblue!60, fill opacity=0.10] (0,1.065) -- (1.325,1.325) -- (1.874,0) -- (0.968,-0.968) -- (0,-1.825) -- (-1.325,-1.325) -- (-1.761,0) -- (-1.325,1.325) -- cycle;
\fill[mtnavy, fill opacity=0.13] (0,1.874) -- (1.325,1.325) -- (1.856,0) -- (1.325,-1.325) -- (0,-1.874) -- (-1.052,-1.052) -- (-1.874,0) -- (-1.27,1.27) -- cycle;
% ---- Base (Qwen3.5-9B)
\draw[c2, line width=1.1pt, dash pattern=on 3pt off 1.6pt, line cap=round] (0,0.703) -- (0.497,0.497) -- (0.703,0) -- (0.497,-0.497) -- (0,-0.703) -- (-0.497,-0.497) -- (-0.703,0) -- (-0.497,0.497) -- cycle;
% ---- Stage 1
\draw[mtblue!60, line width=0.9pt] (0,1.065) -- (1.325,1.325) -- (1.874,0) -- (0.968,-0.968) -- (0,-1.825) -- (-1.325,-1.325) -- (-1.761,0) -- (-1.325,1.325) -- cycle;
% ---- Stage 2 (MedTrace-9B-Next)
\draw[mtnavy, line width=1.5pt] (0,1.874) -- (1.325,1.325) -- (1.856,0) -- (1.325,-1.325) -- (0,-1.874) -- (-1.052,-1.052) -- (-1.874,0) -- (-1.27,1.27) -- cycle;
\path[fill=white, draw=c2, line width=0.8pt] (0,0.703) circle[radius=0.06cm];
\path[fill=white, draw=c2, line width=0.8pt] (0.497,0.497) circle[radius=0.06cm];
\path[fill=white, draw=c2, line width=0.8pt] (0.703,0) circle[radius=0.06cm];
\path[fill=white, draw=c2, line width=0.8pt] (0.497,-0.497) circle[radius=0.06cm];
\path[fill=white, draw=c2, line width=0.8pt] (0,-0.703) circle[radius=0.06cm];
\path[fill=white, draw=c2, line width=0.8pt] (-0.497,-0.497) circle[radius=0.06cm];
\path[fill=white, draw=c2, line width=0.8pt] (-0.703,0) circle[radius=0.06cm];
\path[fill=white, draw=c2, line width=0.8pt] (-0.497,0.497) circle[radius=0.06cm];
\path[fill=mtblue!60, draw=white, line width=0.4pt] (0,1.065) circle[radius=0.062cm];
\path[fill=mtblue!60, draw=white, line width=0.4pt] (1.325,1.325) circle[radius=0.062cm];
\path[fill=mtblue!60, draw=white, line width=0.4pt] (1.874,0) circle[radius=0.062cm];
\path[fill=mtblue!60, draw=white, line width=0.4pt] (0.968,-0.968) circle[radius=0.062cm];
\path[fill=mtblue!60, draw=white, line width=0.4pt] (0,-1.825) circle[radius=0.062cm];
\path[fill=mtblue!60, draw=white, line width=0.4pt] (-1.325,-1.325) circle[radius=0.062cm];
\path[fill=mtblue!60, draw=white, line width=0.4pt] (-1.761,0) circle[radius=0.062cm];
\path[fill=mtblue!60, draw=white, line width=0.4pt] (-1.325,1.325) circle[radius=0.062cm];
\path[fill=mtnavy, draw=white, line width=0.5pt] (0,1.874) circle[radius=0.078cm];
\path[fill=mtnavy, draw=white, line width=0.5pt] (1.325,1.325) circle[radius=0.078cm];
\path[fill=mtnavy, draw=white, line width=0.5pt] (1.856,0) circle[radius=0.078cm];
\path[fill=mtnavy, draw=white, line width=0.5pt] (1.325,-1.325) circle[radius=0.078cm];
\path[fill=mtnavy, draw=white, line width=0.5pt] (0,-1.874) circle[radius=0.078cm];
\path[fill=mtnavy, draw=white, line width=0.5pt] (-1.052,-1.052) circle[radius=0.078cm];
\path[fill=mtnavy, draw=white, line width=0.5pt] (-1.874,0) circle[radius=0.078cm];
\path[fill=mtnavy, draw=white, line width=0.5pt] (-1.27,1.27) circle[radius=0.078cm];
% ---- axis labels
\node[stname, anchor=south, inner sep=0pt] at (0,2.18) {\begin{tabular}{@{}c@{}}{\fontsize{6}{7}\selectfont\color{black}M3CoT}~F1\\[-0.5pt]{\comicfont\fontsize{6}{7}\selectfont{}{\color{c2!85!black}66.3}\,{\color{black!35}/}\,{\color{mtblue!75!black!85}66.7}\,{\color{black!35}/}\,{\color{mtnavy}\bfseries 67.7}}\end{tabular}};
\node[stname, anchor=south west, inner sep=0pt] at (1.541,1.541) {\begin{tabular}{@{}l@{}}{\fontsize{6}{7}\selectfont\color{black}M3CoT}~Acc$_\text{dir}$\\[-0.5pt]{\comicfont\fontsize{6}{7}\selectfont{}{\color{c2!85!black}57.9}\,{\color{black!35}/}\,{\color{mtblue!75!black!85}59.4}\,{\color{black!35}/}\,{\color{mtnavy}\bfseries 59.4}}\end{tabular}};
\node[stname, anchor=west, inner sep=0pt] at (2.18,0) {\begin{tabular}{@{}l@{}}{\fontsize{6}{7}\selectfont\color{black}M3CoT}~Acc$_\text{step}$\\[-0.5pt]{\comicfont\fontsize{6}{7}\selectfont{}{\color{c2!85!black}56.3}\,{\color{black!35}/}\,{\color{mtblue!75!black!85}59.5}\,{\color{black!35}/}\,{\color{mtnavy}\bfseries 59.5}}\end{tabular}};
\node[stname, anchor=north west, inner sep=0pt] at (1.541,-1.541) {\begin{tabular}{@{}l@{}}MedFrameQA\\[-0.5pt]{\comicfont\fontsize{6}{7}\selectfont{}{\color{c2!85!black}54.4}\,{\color{black!35}/}\,{\color{mtblue!75!black!85}57.4}\,{\color{black!35}/}\,{\color{mtnavy}\bfseries 59.6}}\end{tabular}};
\node[stname, anchor=north, inner sep=0pt] at (0,-2.18) {\begin{tabular}{@{}c@{}}PMC-VQA\\[-0.5pt]{\comicfont\fontsize{6}{7}\selectfont{}{\color{c2!85!black}61.8}\,{\color{black!35}/}\,{\color{mtblue!75!black!85}64.1}\,{\color{black!35}/}\,{\color{mtnavy}\bfseries 64.2}}\end{tabular}};
\node[stname, anchor=north east, inner sep=0pt] at (-1.541,-1.541) {\begin{tabular}{@{}r@{}}SLAKE\\[-0.5pt]{\comicfont\fontsize{6}{7}\selectfont{}{\color{c2!85!black}85.9}\,{\color{black!35}/}\,{\color{mtblue!75!black!85}86.8}\,{\color{black!35}/}\,{\color{mtnavy}\bfseries 86.5}}\end{tabular}};
\node[stname, anchor=east, inner sep=0pt] at (-2.18,0) {\begin{tabular}{@{}r@{}}PathVQA\\[-0.5pt]{\comicfont\fontsize{6}{7}\selectfont{}{\color{c2!85!black}75.1}\,{\color{black!35}/}\,{\color{mtblue!75!black!85}84.9}\,{\color{black!35}/}\,{\color{mtnavy}\bfseries 85.9}}\end{tabular}};
\node[stname, anchor=south east, inner sep=0pt] at (-1.541,1.541) {\begin{tabular}{@{}r@{}}VQA-RAD\\[-0.5pt]{\comicfont\fontsize{6}{7}\selectfont{}{\color{c2!85!black}79.3}\,{\color{black!35}/}\,{\color{mtblue!75!black!85}85.3}\,{\color{black!35}/}\,{\color{mtnavy}\bfseries 84.9}}\end{tabular}};
% ---- legend
\node[stleg, anchor=center] at (0,-3.03) {\tikz[baseline=-0.6ex]{\fill[c2, fill opacity=0.08] (0,-0.085) rectangle (0.46,0.085);\draw[c2, line width=1.1pt, dash pattern=on 3pt off 1.6pt, line cap=round] (0,0) -- (0.46,0);\path[fill=white, draw=c2, line width=0.8pt] (0.23,0) circle[radius=0.06cm];}\,Base (Qwen3.5-9B)\hspace{0.9em}\tikz[baseline=-0.6ex]{\fill[mtblue!60, fill opacity=0.10] (0,-0.085) rectangle (0.46,0.085);\draw[mtblue!60, line width=0.9pt] (0,0) -- (0.46,0);\path[fill=mtblue!60, draw=white, line width=0.4pt] (0.23,0) circle[radius=0.062cm];}\,Stage 1\hspace{0.9em}\tikz[baseline=-0.6ex]{\fill[mtnavy, fill opacity=0.13] (0,-0.085) rectangle (0.46,0.085);\draw[mtnavy, line width=1.5pt] (0,0) -- (0.46,0);\path[fill=mtnavy, draw=white, line width=0.5pt] (0.23,0) circle[radius=0.078cm];}\,Stage 2 (MedTrace-9B-Next)};
\end{tikzpicture}
\caption{Performance of Qwen3.5-9B across the two training stages of the CoT-enhanced recipe (Stage~1: step-grounded RL; Stage~2: targeted continuation, which yields MedTrace-9B-Next). Each axis is min--max scaled over the three models.}
\label{fig:stages}
\end{figure}
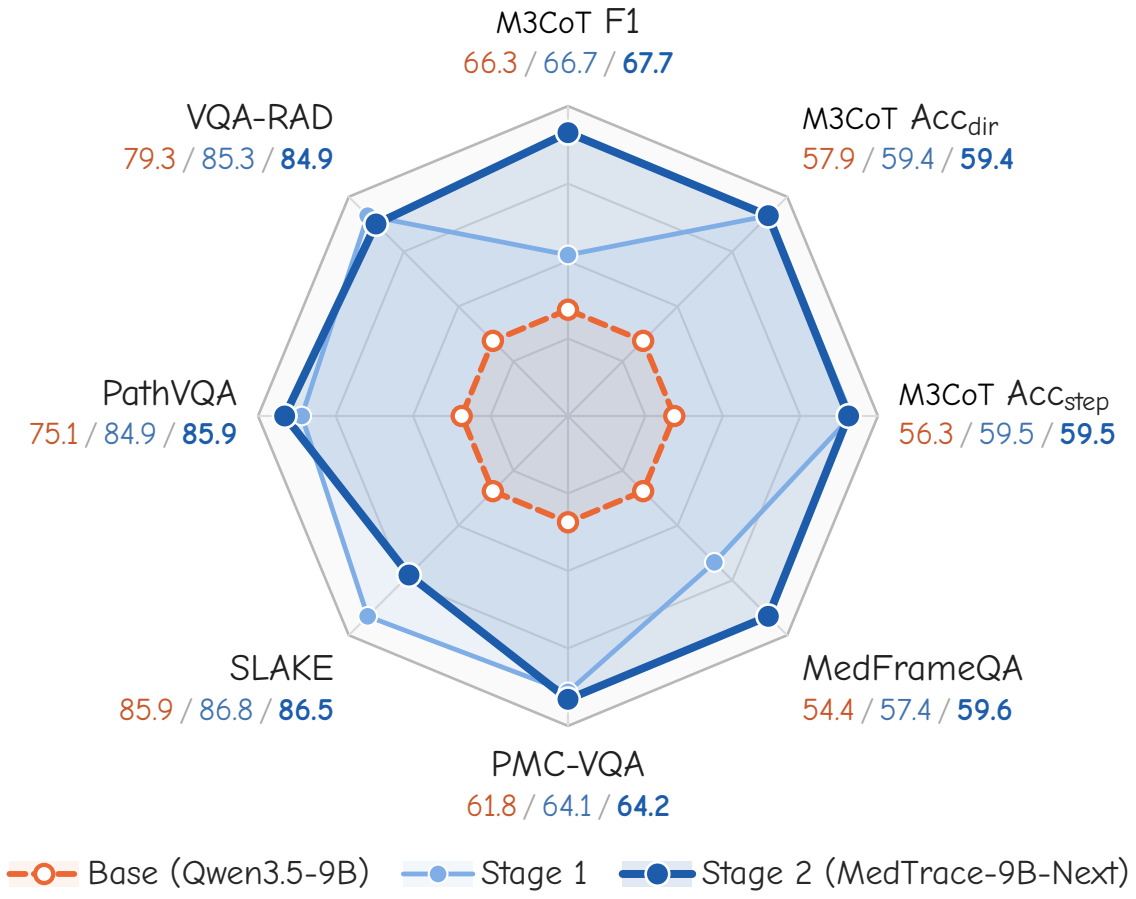

\Cref{fig:stages} traces the two stages at 9B. Stage~1 brings most of the gain, especially on PathVQA (+9.76), VQA-RAD (+5.98), Acc$_\text{step}$ (+3.29), and MedFrameQA (+2.91). Stage~2 adds +0.94 F1, +2.21 on MedFrameQA, and +1.04 on PathVQA, leaving the other benchmarks within 0.5 points. Stage~1 thus mainly improves answers, and Stage~2 reasoning.

% Stage-wise training performance.

\noindent\textbf{Targeted data versus additional steps.}
Continuing Stage~1 for the same 70 steps on its own data is worse than the targeted Stage~2 on M3CoTBench ($-$1.39), MedFrameQA ($-$1.05), and short-answer questions ($-$3.78), so the gain comes from the targeted data rather than from extra training (Stage~2 ablations: \cref{app:ablation}).

%% ---------------------------------------------------------------------------
\subsection{Comparison with RL Algorithms}
\label{sec:exp-rl}

\begin{table}[!htbp]
\centering
\small
\setlength{\tabcolsep}{4pt}
\caption{Comparison with RL algorithms on Qwen3.5-9B using the same CoT-enhanced Stage~1 data and training budget. All accuracies are percentages. DeepSeek-V4.1-Flash judges M3CoTBench answers in every row (\cref{app:metrics}). MFQA denotes MedFrameQA, and VQA is the mean accuracy over PMC-VQA, SLAKE, PathVQA, and VQA-RAD. Avg.\ is the mean of Acc$_\text{dir}$, MFQA, and the four VQA accuracies. Bold denotes the best result in each column. \Cref{tab:app-ablation} gives the per-benchmark results.}
\label{tab:rl}
\adjustbox{max width=\linewidth}{%
\begin{tabular}{l cc c c c}
\toprule
\multirow{2}{*}{\textbf{Method}} & \multicolumn{2}{c}{\textbf{M3CoTBench}} & \multirow{2}{*}{\textbf{MFQA}} & \multirow{2}{*}{\textbf{VQA}} & \multirow{2}{*}{\textbf{Avg.}} \\
\cmidrule(lr){2-3}
& \textbf{Acc$_\text{dir}$} & \textbf{Acc$_\text{step}$} & & & \\
\midrule
Qwen3.5-9B (no RL) & 55.42 & 56.72 & 54.44 & 75.52 & 68.66 \\
\midrule
\grouprow{6}{Answer-level RL algorithms}
GRPO~\citep{shao2024deepseekmath} & 58.48 & \best{59.59} & 56.61 & 78.97 & 71.83 \\
Dr.~GRPO~\citep{liu2025drgrpo} & 58.48 & 58.85 & 57.14 & 77.55 & 70.97 \\
RLOO~\citep{ahmadian2024back} & 57.00 & 58.20 & 57.03 & 76.75 & 70.17 \\
DAPO~\citep{yu2025dapo} & 57.46 & 57.55 & 55.66 & 76.80 & 70.05 \\
GSPO~\citep{zheng2025gspo} & 56.44 & 58.29 & 54.26 & 78.03 & 70.47 \\
\midrule
\grouprow{6}{Step-level RL baselines}
MRPO~\citep{jung2026mrpo} & 57.37 & 57.65 & 55.17 & 76.40 & 69.69 \\
SRaR~\citep{xie2026srar} & 57.83 & 55.70 & 55.00 & 76.41 & 69.75 \\
\midrule
\rowcolor{oursblue} MedTrace (Stage~1) & \best{58.67} & 58.48 & \best{57.35} & \best{80.25} & \best{72.83} \\
\bottomrule
\end{tabular}}
\end{table}

\Cref{tab:rl} compares MedTrace with five answer-level and two step-level RL baselines. MedTrace achieves the highest six-benchmark average (72.83), leading the seven baselines by 1.00 to 3.14 percentage points. GRPO has the highest Acc$_\text{step}$ (59.59), while the two step-level baselines average 69.69 (MRPO) and 69.75 (SRaR). Against RLOO, which shares MedTrace's leave-one-out estimator and normalization, adding step-grounded rewards and segment-level credit improves the average by 2.66 points. The largest gains over RLOO are on VQA-RAD (85.26 vs.\ 75.30) and PathVQA (84.86 vs.\ 80.58).

On MedFrameQA questions with four or five frames, MedTrace leads all seven RL baselines by 2.35 to 3.95 points. On questions with two or three frames, it trails GRPO, Dr.~GRPO, and RLOO by 0.34 to 1.06 points and leads DAPO, GSPO, MRPO, and SRaR by 0.67 to 2.57 points (\cref{tab:app-ablation-frames}).

%% ---------------------------------------------------------------------------
\subsection{Ablation Study}
\label{sec:exp-ablation}

\begin{table}[!htbp]
\centering
\small
\setlength{\tabcolsep}{4pt}
\caption{Ablation study on Qwen3.5-9B with the Stage~1 data and training budget. Each row removes or replaces one component of MedTrace. Columns and protocol follow \cref{tab:rl}. Pooled: every local reward is credited to all tokens. Sequence: all rewards are summed into one advantage per response, with tie-free weights or with the weights $\lambda_c$ of MedTrace. Bold denotes the best result in each column. Per-benchmark results are given in \cref{tab:app-ablation}.}
\label{tab:ablation}
\adjustbox{max width=\linewidth}{%
\begin{tabular}{l cc c c c}
\toprule
\multirow{2}{*}{\textbf{Setting}} & \multicolumn{2}{c}{\textbf{M3CoTBench}} & \multirow{2}{*}{\textbf{MFQA}} & \multirow{2}{*}{\textbf{VQA}} & \multirow{2}{*}{\textbf{Avg.}} \\
\cmidrule(lr){2-3}
& \textbf{Acc$_\text{dir}$} & \textbf{Acc$_\text{step}$} & & & \\
\midrule
\rowcolor{oursblue} MedTrace (Stage~1) & \best{58.67} & 58.48 & 57.35 & \best{80.25} & \best{72.83} \\
\midrule
\grouprow{6}{Reward terms}
$-$ Per-image observation & 57.00 & 58.48 & 55.70 & 78.93 & 71.41 \\
$-$ Conclusion & 57.74 & 56.90 & 55.03 & 77.61 & 70.53 \\
$-$ Image index & 58.02 & 56.07 & 54.37 & 79.90 & 72.00 \\
$-$ Binding & 58.02 & 56.90 & 55.42 & 77.30 & 70.44 \\
\midrule
\grouprow{6}{Reward scoring}
$-$ Text-only judge (rules only) & 56.81 & \best{59.41} & 56.65 & 77.35 & 70.48 \\
$-$ Contrastive check & 56.07 & 58.94 & \best{59.31} & 79.27 & 72.08 \\
\midrule
\grouprow{6}{Credit assignment}
Segment $\rightarrow$ pooled & 57.00 & 58.85 & 55.91 & 78.65 & 71.25 \\
Segment $\rightarrow$ sequence (tie-free) & 58.39 & 57.55 & 55.63 & 77.46 & 70.64 \\
Segment $\rightarrow$ sequence ($\lambda_c$) & 57.74 & 56.90 & 54.72 & 76.84 & 69.97 \\
\midrule
\grouprow{6}{Data components}
$-$ Composed multi-image & 58.02 & 58.20 & 57.35 & 78.94 & 71.85 \\
$-$ Multi-slice volumes & 57.65 & 56.53 & 55.66 & 77.06 & 70.26 \\
\bottomrule
\end{tabular}}
\end{table}

\Cref{tab:ablation} removes or replaces one component at a time under the Stage~1 setting. Every variant lowers the average, by 0.75 to 2.86 points, and none matches MedTrace on Acc$_\text{dir}$.

\begin{figure}[!t]
\centering
\captionsetup{hypcap=false}
\includegraphics[width=0.5\linewidth]{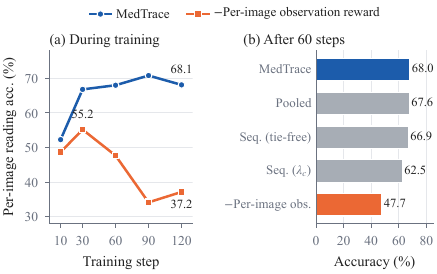}
\caption{Per-image reading accuracy of Qwen3.5-9B during Stage~1 training, scored against the per-image references. (a) MedTrace and the variant without the per-image observation reward. (b) The credit-assignment variants and the variant without the per-image observation reward on the same 816 questions after 60 steps. Per-$K$ results are given in \cref{tab:app-reading}.}
\label{fig:reading}

\par\medskip
\input{figures/case}
\end{figure}

\noindent\textbf{Reward terms.}
Removing any reward term lowers MedFrameQA accuracy by 1.65 to 2.98 points. Binding and conclusion matter most for the average ($-$2.39 and $-$2.30). Without the per-image observation reward, per-image reading accuracy declines during training (\cref{fig:reading}). Even the small image-index term ($\lambda=0.05$), which rewards valid image indices, is needed: without it, MedFrameQA accuracy falls back to the base level (54.37).

\noindent\textbf{Reward scoring.}
Deterministic matching alone lowers the average by 2.35 points, because correct but differently phrased readings earn no credit. Removing the contrastive check, which rejects vague statements the judge would also accept for a distractor label, raises MedFrameQA accuracy but lowers Acc$_\text{dir}$ by 2.60 and PathVQA by 2.97 points.

\noindent\textbf{Credit assignment.}
Pooled credit lowers the average by 1.58 points. Sequence-level credit is 2.19 points lower even with tie-free weights that never let misreading pay off (\cref{app:ablation}), so the gain comes from routing each reward to its own segment. With the weights $\lambda_c$, sequence-level credit lets binding outweigh a misread image and is the worst variant (69.97); crediting binding to the answer alone (\cref{eq:token-advantage}) removes this incentive to misread.

\noindent\textbf{Data components.}
Removing the multi-slice questions lowers the average by 2.57 points and five-frame MedFrameQA accuracy by 5.08 points, likely because slices, like MedFrameQA frames, come from one patient. Removing composed multi-image questions costs 0.98 points, mostly on VQA-RAD (80.08 vs.\ 85.26).

\noindent\textbf{Per-image reading.}
\Cref{fig:reading} scores every observation segment against its reference during training. With the per-image reward, reading accuracy rises from 52.3\% to 66.8--70.8\%; without it, it peaks at 55.2\% and falls to 34.2\% while answer accuracy still improves, the failure mode of the pilot study (\cref{app:pilot}). Segment credit reads most accurately (68.0\%), and sequence-level credit with $\lambda_c$ the worst (62.5\%).

\noindent\textbf{Consistency between conclusions and answers.}
On M3CoTBench, MedTrace-9B contradicts its own conclusion in 4.60\% of responses, against 11.33\% for Qwen3.5-9B, and in 8.29\% vs.\ 35.71\% on multi-select questions, so the answer follows the readings.

\Cref{fig:qualitative} shows two examples where Qwen3.5-9B misreads the radiograph as costophrenic blunting (a) and every CT frame as contrast leakage (b). MedTrace identifies a pleural line without peripheral lung markings and a contained intraluminal pocket, and answers both questions correctly. \Cref{app:case} gives the full responses, and \cref{app:kits23} evaluates per-frame reading on a larger set of mask-labeled CT slices.

\FloatBarrier
\section{Conclusion}
\label{sec:conclusion}

We presented MedTrace, a family of medical vision-language models trained with step-grounded reinforcement learning, which verifies each reading step against existing image annotations and credits the reward to that step. MedTrace-Data scales this supervision by unifying heterogeneous annotations into step-level references and composing multi-image, multi-slice, and knowledge-intensive questions. The two variants are complementary: MedTrace-9B leads on MedFrameQA, while MedTrace-9B-Next improves step-level reasoning and the six-benchmark average. Annotations already collected for medical images can thus serve as process supervision, without reference reasoning traces or learned reward models. In future work, we plan to incorporate omni-modal data to obtain more step-level rewards and to support applications such as voice-based diagnosis and real-time consultation.

\clearpage
\bibliography{main}

@article{hartung2020radiology,
  title   = {How to Create a Great Radiology Report},
  author  = {Hartung, Michael P. and
             Bickle, Ian C. and
             Gaillard, Frank and
             Kanne, Jeffrey P.},
  journal = {RadioGraphics},
  volume  = {40},
  number  = {6},
  pages   = {1658--1670},
  year    = {2020},
  doi     = {10.1148/rg.2020200020}
}

@article{schwartz2011structured,
  title   = {Improving Communication of Diagnostic Radiology
             Findings through Structured Reporting},
  author  = {Schwartz, Lawrence H. and
             Panicek, David M. and
             Berk, Aaron R. and
             Li, Ying and
             Hricak, Hedvig},
  journal = {Radiology},
  volume  = {260},
  number  = {1},
  pages   = {174--181},
  year    = {2011},
  doi     = {10.1148/radiol.11101913}
}

@inproceedings{li2023llavamed,
  title     = {{LLaVA-Med}: Training a Large Language-and-Vision
               Assistant for Biomedicine in One Day},
  author    = {Li, Chunyuan and
               Wong, Cliff and
               Zhang, Sheng and
               Usuyama, Naoto and
               Liu, Haotian and
               Yang, Jianwei and
               Naumann, Tristan and
               Poon, Hoifung and
               Gao, Jianfeng},
  booktitle = {Advances in Neural Information Processing Systems},
  volume    = {36},
  year      = {2023}
}

@inproceedings{jiang2026m3cotbench,
  title     = {{M3CoTBench}: Benchmark Chain-of-Thought of
               {MLLMs} in Medical Image Understanding},
  author    = {Jiang, Juntao and
               Zhang, Jiangning and
               Bi, Yali and
               Bai, Jinsheng and
               Liu, Weixuan and
               Jin, Weiwei and
               Xue, Zhucun and
               Liu, Yong and
               Hu, Xiaobin and
               Yan, Shuicheng},
  booktitle = {International Conference on Learning Representations},
  year      = {2026},
  url       = {https://arxiv.org/abs/2601.08758}
}

@inproceedings{yu2026medframeqa,
  title     = {{MedFrameQA}: A Multi-Image Medical {VQA}
               Benchmark for Clinical Reasoning},
  author    = {Yu, Suhao and
               Wang, Haojin and
               Wu, Juncheng and
               Luo, Luyang and
               Wang, Jingshen and
               Xie, Cihang and
               Rajpurkar, Pranav and
               Yang, Carl and
               Yang, Yang and
               Wang, Kang and
               Yu, Yannan and
               Zhou, Yuyin},
  booktitle = {Proceedings of the 2026 Conference on
               Empirical Methods in Natural Language Processing},
  pages     = {56345--56378},
  year      = {2026},
  publisher = {Association for Computational Linguistics},
  doi       = {10.18653/v1/2026.emnlp-main.2482},
  url       = {https://aclanthology.org/2026.emnlp-main.2482/}
}

@article{antonelli2022medical,
  title   = {The Medical Segmentation Decathlon},
  author  = {Antonelli, Michela and
             Reinke, Annika and
             Bakas, Spyridon and
             others},
  journal = {Nature Communications},
  volume  = {13},
  pages   = {4128},
  year    = {2022},
  doi     = {10.1038/s41467-022-30695-9}
}

@inproceedings{lightman2024verify,
  title     = {Let's Verify Step by Step},
  author    = {Lightman, Hunter and
               Kosaraju, Vineet and
               Burda, Yura and
               Edwards, Harri and
               Baker, Bowen and
               Lee, Teddy and
               Leike, Jan and
               Schulman, John and
               Sutskever, Ilya and
               Cobbe, Karl},
  booktitle = {International Conference on Learning Representations},
  year      = {2024},
  url       = {https://arxiv.org/abs/2305.20050}
}

@article{ahmadian2024back,
  title   = {Back to Basics: Revisiting {REINFORCE} Style
             Optimization for Learning from Human Feedback in
             {LLMs}},
  author  = {Ahmadian, Arash and
             Cremer, Chris and
             Gall{\'e}, Matthias and
             Fadaee, Marzieh and
             Kreutzer, Julia and
             Pietquin, Olivier and
             {\"U}st{\"u}n, Ahmet and
             Hooker, Sara},
  journal = {arXiv preprint arXiv:2402.14740},
  year    = {2024},
  url     = {https://arxiv.org/abs/2402.14740}
}

@misc{qwen2026qwen35,
  title        = {{Qwen3.5}: Towards Native Multimodal Agents},
  author       = {{Qwen Team}},
  year         = {2026},
  month        = feb,
  howpublished = {\url{https://qwen.ai/blog?id=qwen3.5}}
}

@article{zhang2023pmcvqa,
  title   = {{PMC-VQA}: Visual Instruction Tuning for Medical
             Visual Question Answering},
  author  = {Zhang, Xiaoman and
             Wu, Chaoyi and
             Zhao, Ziheng and
             Lin, Weixiong and
             Zhang, Ya and
             Wang, Yanfeng and
             Xie, Weidi},
  journal = {arXiv preprint arXiv:2305.10415},
  year    = {2023},
  url     = {https://arxiv.org/abs/2305.10415}
}

@inproceedings{liu2021slake,
  title     = {{SLAKE}: A Semantically-Labeled Knowledge-Enhanced
               Dataset for Medical Visual Question Answering},
  author    = {Liu, Bo and
               Zhan, Li-Ming and
               Xu, Li and
               Ma, Lin and
               Yang, Yan and
               Wu, Xiao-Ming},
  booktitle = {IEEE International Symposium on Biomedical Imaging (ISBI)},
  pages     = {1650--1654},
  year      = {2021}
}

@article{he2020pathvqa,
  title   = {{PathVQA}: 30000+ Questions for Medical Visual
             Question Answering},
  author  = {He, Xuehai and
             Zhang, Yichen and
             Mou, Luntian and
             Xing, Eric and
             Xie, Pengtao},
  journal = {arXiv preprint arXiv:2003.10286},
  year    = {2020},
  url     = {https://arxiv.org/abs/2003.10286}
}

@article{lau2018vqarad,
  title   = {A Dataset of Clinically Generated Visual Questions
             and Answers about Radiology Images},
  author  = {Lau, Jason J. and
             Gayen, Soumya and
             Ben Abacha, Asma and
             Demner-Fushman, Dina},
  journal = {Scientific Data},
  volume  = {5},
  pages   = {180251},
  year    = {2018},
  doi     = {10.1038/sdata.2018.251}
}

@inproceedings{sheng2025hybridflow,
  title     = {{HybridFlow}: A Flexible and Efficient {RLHF} Framework},
  author    = {Sheng, Guangming and
               Zhang, Chi and
               Ye, Zilingfeng and
               Wu, Xibin and
               Zhang, Wang and
               Zhang, Ru and
               Peng, Yanghua and
               Lin, Haibin and
               Wu, Chuan},
  booktitle = {Proceedings of the Twentieth European Conference on
               Computer Systems (EuroSys)},
  year      = {2025},
  doi       = {10.1145/3689031.3696075}
}

@article{wang2025internvl35,
  title   = {{InternVL3.5}: Advancing Open-Source Multimodal Models in Versatility, Reasoning, and Efficiency},
  author  = {Wang, Weiyun and others},
  journal = {arXiv preprint arXiv:2508.18265},
  year    = {2025}
}

@article{bai2025qwen3vl,
  title   = {{Qwen3-VL} Technical Report},
  author  = {Bai, Shuai and others},
  journal = {arXiv preprint arXiv:2511.21631},
  year    = {2025}
}

@inproceedings{xu2025llavacot,
  title     = {{LLaVA-CoT}: Let Vision Language Models Reason Step-by-Step},
  author    = {Xu, Guowei and Jin, Peng and Wu, Ziang and Li, Hao and Song, Yibing and Sun, Lichao and Yuan, Li},
  booktitle = {Proceedings of the IEEE/CVF International Conference on Computer Vision (ICCV)},
  pages     = {2087--2098},
  year      = {2025}
}

@article{chen2024huatuogptvision,
  title   = {{HuatuoGPT-Vision}, Towards Injecting Medical Visual Knowledge into Multimodal {LLMs} at Scale},
  author  = {Chen, Junying and others},
  journal = {arXiv preprint arXiv:2406.19280},
  year    = {2024}
}

@article{lasa2025lingshu,
  title   = {Lingshu: A Generalist Foundation Model for Unified Multimodal Medical Understanding and Reasoning},
  author  = {{LASA Team}},
  journal = {arXiv preprint arXiv:2506.07044},
  year    = {2025}
}

@article{jiang2025hulumed,
  title   = {{Hulu-Med}: A Transparent Generalist Model towards Holistic Medical Vision-Language Understanding},
  author  = {Jiang, Songtao and Wang, Yuan and others},
  journal = {arXiv preprint arXiv:2510.08668},
  year    = {2025}
}

@article{sellergren2025medgemma,
  title   = {{MedGemma} Technical Report},
  author  = {Sellergren, Andrew and others},
  journal = {arXiv preprint arXiv:2507.05201},
  year    = {2025}
}

@article{shao2024deepseekmath,
  title   = {{DeepSeekMath}: Pushing the Limits of Mathematical Reasoning in Open Language Models},
  author  = {Shao, Zhihong and Wang, Peiyi and Zhu, Qihao and Xu, Runxin and Song, Junxiao and Bi, Xiao and Zhang, Haowei and Zhang, Mingchuan and Li, Y. K. and Wu, Y. and Guo, Daya},
  journal = {arXiv preprint arXiv:2402.03300},
  year    = {2024}
}

@article{yu2025dapo,
  title   = {{DAPO}: An Open-Source {LLM} Reinforcement Learning System at Scale},
  author  = {Yu, Qiying and others},
  journal = {arXiv preprint arXiv:2503.14476},
  year    = {2025}
}

@article{zheng2025gspo,
  title   = {Group Sequence Policy Optimization},
  author  = {Zheng, Chujie and others},
  journal = {arXiv preprint arXiv:2507.18071},
  year    = {2025}
}

@article{liu2025drgrpo,
  title   = {Understanding {R1-Zero}-Like Training: A Critical Perspective},
  author  = {Liu, Zichen and Chen, Changyu and Li, Wenjun and Qi, Penghui and Pang, Tianyu and Du, Chao and Lee, Wee Sun and Lin, Min},
  journal = {arXiv preprint arXiv:2503.20783},
  year    = {2025}
}

@inproceedings{deria2026medmo,
  title     = {{MedMO}: Grounding and Understanding Multimodal Large Language Model for Medical Images},
  author    = {Deria, Ankan and Kumar, Komal and Dukre, Adinath Madhavrao and Segal, Eran and Khan, Salman and Razzak, Imran},
  booktitle = {Proceedings of the IEEE/CVF Conference on Computer Vision and Pattern Recognition (CVPR)},
  year      = {2026}
}

@article{lai2025medr1,
  title   = {{Med-R1}: Reinforcement Learning for Generalizable Medical Reasoning in Vision-Language Models},
  author  = {Lai, Yuxiang and Zhong, Jike and Li, Ming and Zhao, Shitian and others},
  journal = {arXiv preprint arXiv:2503.13939},
  year    = {2025}
}

@inproceedings{pan2025medvlmr1,
  title     = {{MedVLM-R1}: Incentivizing Medical Reasoning Capability of Vision-Language Models ({VLMs}) via Reinforcement Learning},
  author    = {Pan, Jiazhen and others},
  booktitle = {Medical Image Computing and Computer Assisted Intervention (MICCAI)},
  pages     = {337--347},
  year      = {2025}
}

@inproceedings{dai2025qoqmed,
  title     = {{QoQ-Med}: Building Multimodal Clinical Foundation Models with Domain-Aware {GRPO} Training},
  author    = {Dai, Wei and Chen, Peilin and Ekbote, Chanakya and Liang, Paul Pu},
  booktitle = {Advances in Neural Information Processing Systems (NeurIPS)},
  year      = {2025}
}

@inproceedings{xie2025medtrinity,
  title     = {{MedTrinity-25M}: A Large-scale Multimodal Dataset with Multigranular Annotations for Medicine},
  author    = {Xie, Yunfei and Zhou, Ce and others},
  booktitle = {International Conference on Learning Representations (ICLR)},
  year      = {2025}
}

@inproceedings{hu2024omnimedvqa,
  title     = {{OmniMedVQA}: A New Large-Scale Comprehensive Evaluation Benchmark for Medical {LVLM}},
  author    = {Hu, Yutao and Li, Tianbin and Lu, Quanfeng and Shao, Wenqi and He, Junjun and Qiao, Yu and Luo, Ping},
  booktitle = {Proceedings of the IEEE/CVF Conference on Computer Vision and Pattern Recognition (CVPR)},
  pages     = {22170--22183},
  year      = {2024}
}

@inproceedings{jiang2026mcr,
  title     = {Act as You Think: Reinforcing Consistent Reasoning in Medical Visual Question Answering},
  author    = {Jiang, Songtao and Wang, Yuan and Chen, Ruizhe and Zhang, Yan and Luo, Ruilin and Lei, Bohan and Jin, Yeying and Song, Sibo and Yang, Zhibo and Sun, Jimeng and Wu, Jian and Liu, Zuozhu},
  booktitle = {Proceedings of the Annual Meeting of the Association for Computational Linguistics (ACL)},
  year      = {2026}
}

@inproceedings{jung2026mrpo,
  title     = {Breaking Failure Cascades: Step-Aware Reinforcement Learning for Medical Multimodal Reasoning},
  author    = {Jung, Junha and Jeong, Minbyul and Lim, Suhyeon and Jung, Sungwook and Yun, Jaehoon and Roh, Taeyun and Sung, Mujeen and Kang, Jaewoo},
  booktitle = {Proceedings of the Conference on Empirical Methods in Natural Language Processing (EMNLP)},
  year      = {2026}
}

@inproceedings{xie2026srar,
  title     = {Step-wise Rubric Rewards for {LLM} Reasoning},
  author    = {Xie, Weichu and Zhao, Haozhe and Liu, Wenpu and Zhu, Yongfu and Chen, Liang and Ye, Minghao and Chen, Zirong and Xu, Yuqi and Dong, Shuai and Wang, Ziyue and Xu, Xinbo and Shi, Kean and Wu, Ruoyu and Zhang, Xiaoying and Shao, Wenqi and Chang, Baobao and Duan, Nan and Wang, Jiaqi},
  booktitle = {Advances in Neural Information Processing Systems (NeurIPS)},
  year      = {2026},
  url       = {https://arxiv.org/abs/2605.17291}
}

@inproceedings{yun2025medprm,
  title     = {{Med-PRM}: Medical Reasoning Models with Stepwise, Guideline-verified Process Rewards},
  author    = {Yun, Jaehoon and Sohn, Jiwoong and others},
  booktitle = {Proceedings of the Conference on Empirical Methods in Natural Language Processing (EMNLP)},
  pages     = {16554--16571},
  year      = {2025}
}

@inproceedings{guo2025spo,
  title     = {Segment Policy Optimization: Effective Segment-Level Credit Assignment in {RL} for Large Language Models},
  author    = {Guo, Yiran and Xu, Lijie and Liu, Jie and Ye, Dan and Qiu, Shuang},
  booktitle = {Advances in Neural Information Processing Systems (NeurIPS)},
  year      = {2025}
}

@article{jin2021medqa,
  title   = {What Disease Does This Patient Have? {A} Large-Scale Open Domain Question Answering Dataset from Medical Exams},
  author  = {Jin, Di and Pan, Eileen and Oufattole, Nassim and Weng, Wei-Hung and Fang, Hanyi and Szolovits, Peter},
  journal = {Applied Sciences},
  volume  = {11},
  number  = {14},
  pages   = {6421},
  year    = {2021}
}

@inproceedings{pal2022medmcqa,
  title     = {{MedMCQA}: A Large-scale Multi-Subject Multi-Choice Dataset for Medical domain Question Answering},
  author    = {Pal, Ankit and Umapathi, Logesh Kumar and Sankarasubbu, Malaikannan},
  booktitle = {Proceedings of the Conference on Health, Inference, and Learning (CHIL)},
  series    = {PMLR},
  volume    = {174},
  pages     = {248--260},
  year      = {2022}
}

@inproceedings{jin2019pubmedqa,
  title     = {{PubMedQA}: A Dataset for Biomedical Research Question Answering},
  author    = {Jin, Qiao and Dhingra, Bhuwan and Liu, Zhengping and Cohen, William and Lu, Xinghua},
  booktitle = {Proceedings of the Conference on Empirical Methods in Natural Language Processing and the International Joint Conference on Natural Language Processing (EMNLP-IJCNLP)},
  pages     = {2567--2577},
  year      = {2019}
}

@inproceedings{xiao2026perceptionr1,
  title     = {Perception-R1: Advancing Multimodal Reasoning Capabilities of MLLMs via Visual Perception Reward},
  author    = {Xiao, Tong and Xu, Xin and Huang, Zhenya and Gao, Hongyu and Liu, Quan and Liu, Qi and Chen, Enhong},
  booktitle = {International Conference on Learning Representations (ICLR)},
  year      = {2026}
}

\clearpage
\appendix
% Bound the natural width of a float's contents without forcing pagination.
\newsavebox{\appendixcontentbox}
\newenvironment{appendixfit}{%
  \begin{lrbox}{\appendixcontentbox}%
}{%
  \end{lrbox}%
  \ifdim\wd\appendixcontentbox>\linewidth
    \resizebox{\linewidth}{!}{\usebox{\appendixcontentbox}}%
  \else
    \usebox{\appendixcontentbox}%
  \fi
}

\section{Pilot Study}
\label{app:pilot}
The pilot study in \cref{sec:introduction} evaluates Qwen3.5-9B on a held-out development split of MedTrace-Data that has ground truth for every image. We sample 50 questions each from composed multi-image questions, OmniMedVQA, and MSD volumes, which gives 150 questions in total, 90 of them with multiple images. The model answers with greedy decoding in the structured format used for training, and each image reading is scored by deterministic matching. On the 90 multi-image questions, the model reaches 74.4\% accuracy, but it reads every image correctly in only 15.6\% of them. Even among the questions it answers correctly, 80.6\% contain at least one misread image. When the model reads every image correctly, it answers 92.9\% of the questions correctly. When it misreads at least one image, its accuracy drops to 71.1\%. In six misread cases, the misread images point to a single option, and the model picks that option five times. \Cref{tab:app-pilot} breaks the results down by the number of images $K$. We leave out $K=5$ because it has only four questions. The share of questions with every image read correctly does not drop steadily as $K$ grows.

\begin{table}[h]
\centering\small
\caption{Pilot study of Qwen3.5-9B on multi-image questions from the held-out development split, grouped by the number of images $K$.}
\label{tab:app-pilot}
\begin{appendixfit}
\begin{tabular}{c c c c}
\toprule
$K$ & $n$ & All read correctly (\%) & Accuracy (\%) \\
\midrule
2 & 23 & 8.7 & 87.0 \\
3 & 30 & 16.7 & 73.3 \\
4 & 33 & 21.2 & 69.7 \\
\bottomrule
\end{tabular}
\end{appendixfit}
\end{table}

\section{Additional Experimental Setup}
\label{app:setup}

% Defined here so that it floats to the top of the page where Appendix C starts.
\begin{table}[tp]
\centering\small
\setlength{\tabcolsep}{5.5pt}
\caption{Full results on M3CoTBench under the official protocol. Bold and underline denote the best and second-best results in each column among non-proprietary models. $^\dagger$Claude-Sonnet-5.5 declined to answer part of the reasoning-step evaluation for safety reasons. Only Acc$_\text{dir}$ is valid, and the other metrics are not reported.}
\label{tab:app-m3cot}
\begin{appendixfit}
\begin{tabular}{l ccc ccc cc}
\toprule
\multirow{2}{*}{\textbf{Model}} & \multicolumn{3}{c}{\textbf{Step quality}} & \multicolumn{3}{c}{\textbf{Answer accuracy}} & \multicolumn{2}{c}{\textbf{Reasoning process}} \\
\cmidrule(lr){2-4}\cmidrule(lr){5-7}\cmidrule(lr){8-9}
& \textbf{F1}$\uparrow$ & \textbf{P}$\uparrow$ & \textbf{R}$\uparrow$ & \textbf{Acc$_\text{dir}$}$\uparrow$ & \textbf{Acc$_\text{step}$}$\uparrow$ & \textbf{I} & \textbf{E}$\uparrow$ & \textbf{L}$\downarrow$ \\
\midrule
\grouprow{9}{Proprietary models}
GPT-6.1-Terra & 59.88 & 69.03 & 52.87 & 59.36 & 61.54 & +2.18 & 0.15 & 1.43 \\
Gemini-3.8-Flash & 74.69 & 75.40 & 74.00 & 66.48 & 69.76 & +3.28 & 0.09 & 1.50 \\
Claude-Sonnet-5.5 & $-^\dagger$ & $-^\dagger$ & $-^\dagger$ & 58.40 & $-^\dagger$ & $-^\dagger$ & $-^\dagger$ & $-^\dagger$ \\
DeepSeek-V4.1-Flash & 66.87 & 66.57 & 67.17 & 56.77 & 58.97 & +2.21 & 0.27 & 5.36 \\
\midrule
\grouprow{9}{Open-source general-purpose models}
InternVL3.5-8B & 56.48 & 60.61 & 52.88 & 56.81 & 53.61 & $-$3.20 & 0.10 & 18.27 \\
LLaVA-CoT-11B & 49.80 & 54.08 & 46.15 & 40.08 & 36.75 & $-$3.33 & 0.06 & \best{1.56} \\
Qwen3-VL-8B-Instruct & 55.17 & 52.74 & 57.84 & 51.30 & 46.62 & $-$4.68 & 0.04 & 93.94 \\
Qwen3-VL-8B-Thinking & 59.87 & 59.84 & 59.91 & 48.33 & 52.83 & +4.50 & 0.02 & 2.79 \\
Qwen3.5-4B & 66.72 & \second{66.41} & 67.03 & 53.89 & 55.28 & +1.39 & 0.33 & 3.30 \\
Qwen3.5-9B & 66.31 & 66.25 & 66.37 & 57.92 & 56.26 & $-$1.67 & 0.26 & \second{2.54} \\
\midrule
\grouprow{9}{Medical models}
LLaVA-Med-7B & 30.51 & 36.33 & 26.30 & 29.38 & 29.29 & $-$0.09 & 0.35 & 3.22 \\
HuatuoGPT-Vision-7B & 49.45 & 51.17 & 47.85 & 41.89 & 34.94 & $-$6.95 & 0.21 & 5.92 \\
Lingshu-7B & 57.57 & 63.96 & 52.34 & 50.00 & 42.08 & $-$7.92 & 0.30 & 8.37 \\
Hulu-Med-7B & 52.36 & 58.93 & 47.10 & 57.00 & 46.62 & $-$10.38 & 0.09 & 14.02 \\
MedGemma-4B & 48.13 & 50.29 & 46.14 & 43.33 & 41.29 & $-$2.04 & 0.05 & 20.61 \\
HealthGPT-3.8B & 32.56 & 47.27 & 24.83 & 44.11 & 41.98 & $-$2.13 & 0.06 & 15.36 \\
\midrule
\grouprow{9}{MedTrace family}
\rowcolor{oursblue} MedTrace-4B & 64.64 & 64.65 & 64.64 & 50.95 & 55.75 & +4.80 & 0.41 & 4.78 \\
\rowcolor{oursblue} MedTrace-4B-Next & \best{68.10} & \best{67.81} & 68.40 & 56.54 & \second{58.11} & +1.57 & 0.39 & 3.36 \\
\rowcolor{oursblue} MedTrace-9B & 65.36 & 62.00 & \second{69.11} & \best{59.69} & 57.32 & $-$2.36 & \second{0.51} & 3.57 \\
\rowcolor{oursblue} MedTrace-9B-Next & \second{67.67} & 63.91 & \best{71.90} & \second{59.41} & \best{59.50} & +0.09 & \best{0.55} & 3.50 \\
\bottomrule
\end{tabular}
\end{appendixfit}
\end{table}

\subsection{Reward Implementation}
\label{app:reward}

\noindent\textbf{Matching and judge.} Scores use deterministic matching first, with label, negation, nested-label, and modality normalization; a statement that affirms several candidate labels is scored zero. Paraphrases that matching cannot resolve are sent to an independent judge DeepSeek-V4.1-Flash, which sees only the step type, the reference, and the statement, never the image. The judge answers \emph{agree}, \emph{contradict}, or \emph{unclear}, and only \emph{agree} earns credit; unclear verdicts, failed calls, and hedged statements over 60 words score zero. When the judge agrees, it rechecks the same statement against a distractor label, and a statement accepted for both (\eg, ``an abnormality is visible'') scores zero, so vague readings cannot earn credit.

\noindent\textbf{Binding.} The option implied by the readings is derived from the question template (\eg, which image shows a finding or how many images show it). Binding is undefined for knowledge-grounded and largest-slice questions, and it is absent rather than zero when the readings do not determine a unique option.

\noindent\textbf{Answer scoring.} Answers are scored by normalized exact match, with set equality for multi-select questions. In Stage~2, multi-select answers are scored by set F1 and short answers by token F1.

\noindent\textbf{Weights and edge cases.} We use $\lambda_{\mathrm{ans}}=1$, $\lambda_{\mathrm{obs}_k}=0.5$,
$\lambda_{\mathrm{con}}=0.5$, $\lambda_{\mathrm{bind}}=0.25$, and $\lambda_{\mathrm{mod}}=\lambda_{\mathrm{fmt}}=0.1$. An auxiliary image-index term with $\lambda_{\mathrm{idx}}=0.05$ applies to questions without per-image references: it rewards observation segments that carry valid image indices, one per image and within range, instead of the placeholder index copied from the prompt. If a scored segment is missing, its term falls back to all tokens, so omitting a step is still penalized. An invalid format sets all rewards of the response to zero.

\subsection{Metrics}
\label{app:metrics}

We compute all M3CoTBench metrics exactly as in the original benchmark~\citep{jiang2026m3cotbench}. Each model answers every question twice, once with the official direct prompt and once with the official step-by-step prompt. As in the official protocol, GPT-4o and Llama-3.3-70B-Instruct-Turbo each extract the final answer from a response and check it against the ground truth, and we average the accuracy given by the two judges. Acc$_\text{dir}$ and Acc$_\text{step}$ are the accuracies with the direct and the step-by-step prompt. The impact $\mathrm{I}=\mathrm{Acc}_\text{step}-\mathrm{Acc}_\text{dir}$ is positive when answering step by step helps. To score the reasoning itself, GPT-4o splits each step-by-step response into short steps of four kinds, namely the examination modality, the key image features, the conclusion, and any further analysis. It then matches these steps with the annotated reference reasoning. Modality and conclusion steps must agree strictly with the reference, while feature and analysis steps only need to largely overlap with it. Let $\mathcal{S}_i$ be the steps of the response to question $i$ and $\mathcal{A}_i$ the reference path that overlaps most with $\mathcal{S}_i$, so that $\mathcal{S}_i\cap\mathcal{A}_i$ are the matched steps. Over $N$ questions, precision and recall are
\begin{equation}
\mathrm{P}=\frac{1}{N}\sum_{i=1}^{N}\frac{|\mathcal{S}_i\cap\mathcal{A}_i|}{|\mathcal{S}_i|},\qquad
\mathrm{R}=\frac{1}{N}\sum_{i=1}^{N}\frac{|\mathcal{S}_i\cap\mathcal{A}_i|}{|\mathcal{A}_i|},
\label{eq:app-m3cot-pr}
\end{equation}
and F1 is their harmonic mean, $\mathrm{F1}=2\,\mathrm{P}\,\mathrm{R}/(\mathrm{P}+\mathrm{R})$. The efficiency $\mathrm{E}=\sum_{i=1}^{N}|\mathcal{S}_i\cap\mathcal{A}_i|/T_\text{step}$ is the number of matched steps per unit of inference time, where $T_\text{step}$ and $T_\text{dir}$ are the total inference times with the step-by-step and the direct prompt. The latency $\mathrm{L}=T_\text{step}/T_\text{dir}$ measures how much longer step-by-step answering takes than direct answering. A higher E and a lower L are better. The main comparison in \cref{tab:main}, the stage-wise results in \cref{fig:stages}, and the full results in \cref{tab:app-m3cot} all use exactly these official judges. Judging the many training variants with these APIs would be costly, so the RL comparison and the ablations in \cref{tab:rl,tab:ablation,tab:app-ablation} use DeepSeek-V4.1-Flash as a single answer judge instead, as described in \cref{app:ablation}. MedFrameQA~\citep{yu2026medframeqa} contains 2,851 single-choice questions, each with two to five frames. We evaluate it with the official prompt and configuration and report accuracy, the share of questions answered with the correct option. As in the original benchmark, \cref{tab:app-medframeqa,tab:app-medframeqa-system} also break this accuracy down by number of frames, imaging modality, and body system. For PMC-VQA, SLAKE, PathVQA, and VQA-RAD, we report answer accuracy.

\section{Full M3CoTBench Results}
\label{app:m3cot}

\Cref{tab:app-m3cot} reports all official M3CoTBench metrics. Gemini-3.8-Flash has the best step quality and answer accuracy overall. Against the medical models, all four MedTrace models score higher on step-level F1, recall, Acc$_\text{step}$, and E. Their F1 lies between 64.64 and 68.10, while the best medical model reaches 57.57, and their Acc$_\text{step}$ is more than 9 points higher than that of any medical model. Every medical model becomes less accurate when it answers step by step, with I between $-$0.09 and $-$10.38, whereas three of the four MedTrace models become more accurate, by up to 4.80 points. With direct answering, MedTrace-9B and MedTrace-9B-Next reach 59.69 and 59.41, above the best medical model at 57.00.

\section{MedFrameQA Breakdown}
\label{app:medframeqa}

\Cref{tab:app-medframeqa} breaks down MedFrameQA accuracy by the number of frames and the imaging modality. All four MedTrace models beat every medical model for every number of frames and every modality. Overall, they reach 53.84\% to 62.61\%, while the best medical model reaches 44.97\%. MedTrace-9B is the most accurate of all models, proprietary ones included, for every number of frames and every modality. \Cref{tab:app-medframeqa-system} shows the same pattern by body system, where all four MedTrace models beat every medical model in all nine systems.

\begin{table}[tp]
\centering\small
\setlength{\tabcolsep}{4.5pt}
\caption{Accuracy (\%) on MedFrameQA with the official prompt and configuration, by number of frames and imaging modality. The second header row gives the number of questions. \textit{SD} is the standard deviation across the four frame-count groups. US: ultrasound. Bold and underline denote the best and second-best results in each column among non-proprietary models.}
\label{tab:app-medframeqa}
\begin{appendixfit}
\begin{tabular}{l cccc c ccccc c}
\toprule
\multirow{2}{*}{\textbf{Model}} & \multicolumn{5}{c}{\textbf{Accuracy (\%) by frame count}} & \multicolumn{5}{c}{\textbf{Accuracy (\%) by modality}} & \multirow{2}{*}{\textbf{Overall}} \\
\cmidrule(lr){2-6}\cmidrule(lr){7-11}
& \textbf{2} & \textbf{3} & \textbf{4} & \textbf{5} & \textit{SD} & \textbf{CT} & \textbf{MRI} & \textbf{US} & \textbf{X-ray} & \textbf{Other} & \\
& \scriptsize 1,186 & \scriptsize 602 & \scriptsize 256 & \scriptsize 807 & & \scriptsize 1,072 & \scriptsize 959 & \scriptsize 387 & \scriptsize 301 & \scriptsize 132 & \scriptsize 2,851 \\
\midrule
\grouprow{12}{Proprietary models}
GPT-6.1-Terra & 58.77 & 56.15 & 61.33 & 62.58 & 2.47 & 59.70 & 59.12 & 59.95 & 60.47 & 57.58 & 59.52 \\
Gemini-3.8-Flash & 55.40 & 59.30 & 59.38 & 57.50 & 1.63 & 57.93 & 57.04 & 59.43 & 52.49 & 56.06 & 57.17 \\
Claude-Sonnet-5.5 & 52.61 & 50.33 & 56.64 & 55.14 & 2.41 & 53.36 & 52.55 & 53.75 & 55.48 & 50.00 & 53.21 \\
DeepSeek-V4.1-Flash & 57.50 & 56.15 & 55.86 & 60.72 & 1.93 & 59.42 & 57.04 & 55.81 & 60.13 & 54.55 & 57.98 \\
\midrule
\grouprow{12}{Open-source general-purpose models}
InternVL3.5-8B & 49.41 & 48.01 & 50.78 & 51.05 & 1.21 & 48.79 & 49.53 & 52.71 & 51.16 & 46.21 & 49.70 \\
LLaVA-CoT-11B & 38.87 & 39.04 & 42.58 & 39.16 & 1.54 & 36.66 & 40.46 & 40.83 & 42.52 & 40.91 & 39.32 \\
Qwen3-VL-8B-Instruct & 44.18 & 44.52 & 43.75 & 43.37 & 0.43 & 42.82 & 43.69 & 44.70 & 44.52 & 52.27 & 43.98 \\
Qwen3-VL-8B-Thinking & 43.42 & 42.19 & 41.02 & 46.84 & 2.18 & 43.10 & 43.38 & 44.44 & 46.18 & 47.73 & 43.91 \\
Qwen3.5-4B & 50.17 & 50.17 & 49.22 & 48.33 & 0.77 & 47.95 & 48.70 & 50.90 & 50.83 & 62.12 & 49.56 \\
Qwen3.5-9B & 55.65 & 54.65 & 52.34 & 53.16 & 1.28 & 54.94 & 52.55 & 54.52 & 55.15 & 62.12 & 54.44 \\
\midrule
\grouprow{12}{Medical models}
LLaVA-Med-7B & 34.23 & 33.72 & 33.59 & 32.71 & 0.55 & 33.77 & 33.37 & 32.82 & 34.22 & 35.61 & 33.64 \\
HuatuoGPT-Vision-7B & 42.66 & 43.19 & 44.53 & 49.81 & 2.83 & 46.64 & 43.80 & 45.74 & 41.53 & 45.45 & 44.97 \\
Lingshu-7B & 42.24 & 43.85 & 40.62 & 38.17 & 2.10 & 41.51 & 39.94 & 44.19 & 40.53 & 42.42 & 41.28 \\
Hulu-Med-7B & 42.33 & 44.35 & 44.53 & 47.83 & 1.97 & 45.24 & 43.27 & 42.38 & 49.83 & 41.67 & 44.51 \\
\midrule
\grouprow{12}{MedTrace family}
\rowcolor{oursblue} MedTrace-4B & 58.18 & 57.97 & 56.64 & 60.35 & 1.33 & 59.33 & 56.93 & \second{58.14} & 60.13 & \second{62.88} & 58.61 \\
\rowcolor{oursblue} MedTrace-4B-Next & 53.54 & 52.82 & 49.61 & 56.38 & 2.41 & 54.85 & 52.76 & 51.16 & 56.81 & 54.55 & 53.84 \\
\rowcolor{oursblue} MedTrace-9B & \best{61.89} & \best{63.12} & \best{61.72} & \best{63.57} & 0.79 & \best{62.41} & \best{61.94} & \best{61.24} & \best{64.12} & \best{69.70} & \best{62.61} \\
\rowcolor{oursblue} MedTrace-9B-Next & \second{58.43} & \second{58.64} & \second{60.55} & \second{61.59} & 1.32 & \second{60.54} & \second{58.39} & 57.88 & \second{60.47} & \second{62.88} & \second{59.56} \\
\bottomrule
\end{tabular}
\end{appendixfit}
\end{table}

\begin{table}[tp]
\centering\small
\setlength{\tabcolsep}{4.5pt}
\caption{Accuracy (\%) on MedFrameQA with the official prompt and configuration, by body system. The second header row gives the number of questions. CNS: central nervous, RES: respiratory, CIR: circulatory, DIG: digestive, URI: urinary, REP: reproductive, END: endocrine, MSK: musculoskeletal, AUX: auxiliary. Bold and underline denote the best and second-best results in each column among non-proprietary models.}
\label{tab:app-medframeqa-system}
\begin{appendixfit}
\begin{tabular}{l ccccccccc c}
\toprule
\textbf{Model} & \textbf{CNS} & \textbf{RES} & \textbf{CIR} & \textbf{DIG} & \textbf{URI} & \textbf{REP} & \textbf{END} & \textbf{MSK} & \textbf{AUX} & \textbf{Overall} \\
& \scriptsize 254 & \scriptsize 230 & \scriptsize 201 & \scriptsize 402 & \scriptsize 216 & \scriptsize 473 & \scriptsize 251 & \scriptsize 578 & \scriptsize 246 & \scriptsize 2,851 \\
\midrule
\grouprow{11}{Proprietary models}
GPT-6.1-Terra & 55.12 & 59.13 & 58.71 & 59.20 & 59.26 & 55.81 & 63.75 & 64.53 & 56.91 & 59.52 \\
Gemini-3.8-Flash & 55.91 & 52.17 & 56.22 & 55.47 & 60.65 & 52.85 & 64.54 & 58.65 & 60.98 & 57.17 \\
Claude-Sonnet-5.5 & 50.00 & 52.61 & 54.23 & 46.52 & 58.80 & 51.37 & 55.78 & 58.48 & 50.81 & 53.21 \\
DeepSeek-V4.1-Flash & 53.54 & 63.04 & 56.72 & 55.97 & 60.19 & 54.55 & 58.96 & 60.55 & 59.76 & 57.98 \\
\midrule
\grouprow{11}{Open-source general-purpose models}
InternVL3.5-8B & 46.46 & 54.78 & 51.74 & 46.77 & 45.83 & 49.89 & 46.22 & 54.50 & 46.75 & 49.70 \\
LLaVA-CoT-11B & 35.04 & 39.13 & 39.30 & 40.55 & 37.04 & 36.79 & 39.84 & 44.12 & 36.99 & 39.32 \\
Qwen3-VL-8B-Instruct & 46.46 & 42.61 & 44.78 & 44.78 & 39.81 & 44.40 & 42.23 & 44.81 & 43.50 & 43.98 \\
Qwen3-VL-8B-Thinking & 42.91 & 42.17 & 42.79 & 44.28 & 43.06 & 44.19 & 40.24 & 48.44 & 40.24 & 43.91 \\
Qwen3.5-4B & 49.61 & 50.87 & 49.25 & 49.75 & 47.22 & 47.57 & 51.79 & 48.62 & 54.07 & 49.56 \\
Qwen3.5-9B & 52.76 & 57.83 & 57.21 & 51.99 & 50.93 & 51.80 & 62.95 & 54.67 & 53.66 & 54.44 \\
\midrule
\grouprow{11}{Medical models}
LLaVA-Med-7B & 35.04 & 30.43 & 36.82 & 33.83 & 31.48 & 32.14 & 31.08 & 35.64 & 34.96 & 33.64 \\
HuatuoGPT-Vision-7B & 44.88 & 50.00 & 49.25 & 42.54 & 50.46 & 42.71 & 45.82 & 43.77 & 42.28 & 44.97 \\
Lingshu-7B & 42.52 & 45.22 & 43.78 & 40.80 & 37.04 & 45.24 & 43.03 & 36.33 & 41.06 & 41.28 \\
Hulu-Med-7B & 48.43 & 50.43 & 44.78 & 45.77 & 43.06 & 41.23 & 41.43 & 45.85 & 40.24 & 44.51 \\
\midrule
\grouprow{11}{MedTrace family}
\rowcolor{oursblue} MedTrace-4B & 56.69 & \second{62.17} & 60.20 & 56.22 & 58.80 & \second{58.14} & 59.36 & 59.00 & \second{58.94} & 58.61 \\
\rowcolor{oursblue} MedTrace-4B-Next & 51.97 & 58.26 & 57.21 & 52.74 & 52.78 & 50.95 & 53.39 & 53.29 & \second{58.94} & 53.84 \\
\rowcolor{oursblue} MedTrace-9B & \best{61.42} & \best{65.65} & \best{65.17} & \best{59.45} & \second{59.26} & \best{61.95} & \best{66.14} & \best{62.46} & \best{65.04} & \best{62.61} \\
\rowcolor{oursblue} MedTrace-9B-Next & \second{57.48} & 61.74 & \second{64.68} & \second{57.21} & \best{63.43} & 54.76 & \second{64.94} & \second{59.86} & \second{58.94} & \second{59.56} \\
\bottomrule
\end{tabular}
\end{appendixfit}
\end{table}

\section{Full Ablation Results}
\label{app:ablation}

\noindent\textbf{Protocol.} The seven RL baselines in \cref{sec:exp-rl} start from Qwen3.5-9B and use the same CoT-enhanced data and training budget as MedTrace (Stage~1). The Stage~1 ablations use the same starting model and budget, with the changes listed in \cref{tab:app-ablation}. M3CoTBench uses the official direct and step-by-step prompts, and the answers of every row, including the base model, are scored by DeepSeek-V4.1-Flash instead of the official judges (\cref{app:metrics}). MedFrameQA uses the official prompt and evaluation configuration, and the four VQA test splits use the training prompt format, as in \cref{tab:main}. \Cref{tab:app-ablation} reports every benchmark, and \cref{tab:app-ablation-frames,tab:app-ablation-system} break down MedFrameQA.

\begin{table}[tp]
\centering\small
\setlength{\tabcolsep}{3pt}
\caption{Full ablation results on Qwen3.5-9B. M3CoTBench accuracy (\%) is scored by DeepSeek-V4.1-Flash for all rows, so it differs from \cref{tab:main}. MedFrameQA and the four VQA test splits follow the protocol of \cref{tab:main}. Avg.: mean of Acc$_\text{dir}$, MedFrameQA, and the four test splits. MedTrace-9B is trained on the General recipe, and all other trained rows on the CoT-enhanced recipe. The RL baseline rows give the per-benchmark scores summarized in \cref{tab:rl}.}
\label{tab:app-ablation}
\begin{appendixfit}
\begin{tabular}{l cc c cccc c}
\toprule
\multirow{2}{*}{\textbf{Setting}} & \multicolumn{2}{c}{\textbf{M3CoTBench}} & \multirow{2}{*}{\textbf{MedFrameQA}} & \multirow{2}{*}{\textbf{PMC-VQA}} & \multirow{2}{*}{\textbf{SLAKE}} & \multirow{2}{*}{\textbf{PathVQA}} & \multirow{2}{*}{\textbf{VQA-RAD}} & \multirow{2}{*}{\textbf{Avg.}} \\
\cmidrule(lr){2-3}
& \textbf{Acc$_\text{dir}$} & \textbf{Acc$_\text{step}$} & & & & & & \\
\midrule
Qwen3.5-9B & 55.42 & 56.72 & 54.44 & 61.80 & 85.91 & 75.10 & 79.28 & 68.66 \\
 MedTrace (Stage~1) & 58.67 & 58.48 & 57.35 & 64.10 & 86.76 & 84.86 & 85.26 & 72.83 \\
 MedTrace-9B & 58.20 & 57.09 & 62.61 & 61.15 & 85.92 & 84.00 & 80.88 & 72.13 \\
 MedTrace-9B-Next & 58.67 & 58.94 & 59.56 & 64.20 & 86.48 & 85.90 & 84.86 & 73.28 \\
\midrule
\grouprow{9}{Answer-level RL algorithms}
GRPO & 58.48 & 59.59 & 56.61 & 63.15 & 87.61 & 83.43 & 81.67 & 71.83 \\
Dr.~GRPO & 58.48 & 58.85 & 57.14 & 63.85 & 83.94 & 82.33 & 80.08 & 70.97 \\
RLOO & 57.00 & 58.20 & 57.03 & 63.80 & 87.32 & 80.58 & 75.30 & 70.17 \\
DAPO & 57.46 & 57.55 & 55.66 & 63.15 & 85.35 & 79.00 & 79.68 & 70.05 \\
GSPO & 56.44 & 58.29 & 54.26 & 63.75 & 87.04 & 82.45 & 78.88 & 70.47 \\
\midrule
\grouprow{9}{Step-level RL methods}
MRPO & 57.37 & 57.65 & 55.17 & 64.25 & 83.38 & 78.67 & 79.28 & 69.69 \\
SRaR & 57.83 & 55.70 & 55.00 & 63.15 & 83.94 & 78.47 & 80.08 & 69.75 \\
\midrule
\grouprow{9}{Reward terms}
$-$ Per-image observation & 57.00 & 58.48 & 55.70 & 63.00 & 87.32 & 83.34 & 82.07 & 71.41 \\
$-$ Conclusion & 57.74 & 56.90 & 55.03 & 64.30 & 84.51 & 84.32 & 77.29 & 70.53 \\
$-$ Image index & 58.02 & 56.07 & 54.37 & 63.20 & 87.32 & 83.43 & 85.66 & 72.00 \\
$-$ Binding & 58.02 & 56.90 & 55.42 & 63.65 & 85.63 & 79.45 & 80.48 & 70.44 \\
\midrule
\grouprow{9}{Reward scoring}
$-$ Text-only judge (rules only) & 56.81 & 59.41 & 56.65 & 64.45 & 84.79 & 78.49 & 81.67 & 70.48 \\
$-$ Contrastive check & 56.07 & 58.94 & 59.31 & 63.80 & 87.32 & 81.89 & 84.06 & 72.08 \\
\midrule
\grouprow{9}{Credit assignment}
Segment $\rightarrow$ pooled & 57.00 & 58.85 & 55.91 & 63.00 & 86.20 & 82.93 & 82.47 & 71.25 \\
Segment $\rightarrow$ sequence (tie-free) & 58.39 & 57.55 & 55.63 & 63.85 & 85.07 & 82.03 & 78.88 & 70.64 \\
Segment $\rightarrow$ sequence ($\lambda_c$) & 57.74 & 56.90 & 54.72 & 63.80 & 84.51 & 78.58 & 80.48 & 69.97 \\
\midrule
\grouprow{9}{Data components}
$-$ Composed multi-image & 58.02 & 58.20 & 57.35 & 63.25 & 88.17 & 84.24 & 80.08 & 71.85 \\
$-$ Multi-slice volumes & 57.65 & 56.53 & 55.66 & 63.30 & 85.35 & 80.31 & 79.28 & 70.26 \\
\midrule
\grouprow{9}{Stage~2 (from MedTrace Stage~1)}
MedTrace-9B-Next & 58.67 & 58.94 & 59.56 & 64.20 & 86.48 & 85.90 & 84.86 & 73.28 \\
$-$ Graded F1 scoring & 58.39 & 60.52 & 56.72 & 64.15 & 86.76 & 85.22 & 83.27 & 72.42 \\
$-$ Short-answer set & 58.76 & 59.78 & 56.40 & 64.70 & 87.04 & 85.43 & 83.67 & 72.67 \\
RLOO instead of step-grounded RL & 59.31 & 59.31 & 57.70 & 63.90 & 86.48 & 86.23 & 84.46 & 73.01 \\
\bottomrule
\end{tabular}
\end{appendixfit}
\end{table}

\noindent\textbf{Variants.} The GRPO, Dr.~GRPO, RLOO, DAPO, and GSPO baselines use the answer-level reward. MRPO and SRaR also reward intermediate reasoning steps (\cref{sec:exp-rl}). The reward-term rows remove the per-image observation reward $r_{\mathrm{obs}_k}$, the conclusion reward $r_{\mathrm{con}}$, the image-index term (\cref{app:reward}), or the binding reward $r_{\mathrm{bind}}$. ``Rules only'' scores every step by deterministic matching without the text-only judge, and ``$-$ Contrastive check'' accepts every statement the judge agrees with, without the distractor recheck. Pooled credit drops the indicator in \cref{eq:token-advantage}, so each local reward keeps its own leave-one-out baseline but is credited to all tokens. Sequence-level credit sums all rewards into one scalar per response, whose advantage is applied to every token. The tie-free weights ($\lambda_{\mathrm{mod}}=0.05$, $\lambda_{\mathrm{con}}=0.29$, and $\lambda_{\mathrm{bind}}=0.08$) ensure that, for up to nine images, different combinations of correct and misread images never receive the same total, and that the binding reward is too small to make misreading an image pay off. With the weights $\lambda_c$ of MedTrace, the binding reward can outweigh the penalty for one misread image when $K\geq3$. The data rows remove the composed multi-image questions or the multi-slice questions derived from MSD volumes. In Stage~2, every row continues from MedTrace Stage~1 on the targeted data of \cref{sec:pipeline} and is compared with MedTrace-9B-Next. The Stage~2 ablations score multi-select and short answers by exact match instead of F1, remove the 4,000 short-answer questions and the text-only judge, or replace step-grounded RL with RLOO.

\noindent\textbf{Per-benchmark RL results.} MedTrace (Stage~1) leads all seven RL baselines on Acc$_\text{dir}$, MedFrameQA, PathVQA, and VQA-RAD. SRaR scores below the base model on Acc$_\text{step}$ (55.70 vs.\ 56.72).

\begin{table}[tp]
\centering\small
\setlength{\tabcolsep}{4.5pt}
\caption{MedFrameQA accuracy (\%) of the ablation variants by number of frames and imaging modality, under the protocol of \cref{tab:app-medframeqa}. The second header row gives the number of questions. \textit{SD} is the standard deviation across the four frame-count groups. US: ultrasound.}
\label{tab:app-ablation-frames}
\begin{appendixfit}
\begin{tabular}{l cccc c ccccc c}
\toprule
\multirow{2}{*}{\textbf{Setting}} & \multicolumn{5}{c}{\textbf{Accuracy (\%) by frame count}} & \multicolumn{5}{c}{\textbf{Accuracy (\%) by modality}} & \multirow{2}{*}{\textbf{Overall}} \\
\cmidrule(lr){2-6}\cmidrule(lr){7-11}
& \textbf{2} & \textbf{3} & \textbf{4} & \textbf{5} & \textit{SD} & \textbf{CT} & \textbf{MRI} & \textbf{US} & \textbf{X-ray} & \textbf{Other} & \\
& \scriptsize 1,186 & \scriptsize 602 & \scriptsize 256 & \scriptsize 807 & & \scriptsize 1,072 & \scriptsize 959 & \scriptsize 387 & \scriptsize 301 & \scriptsize 132 & \scriptsize 2,851 \\
\midrule
Qwen3.5-9B & 55.65 & 54.65 & 52.34 & 53.16 & 1.28 & 54.94 & 52.55 & 54.52 & 55.15 & 62.12 & 54.44 \\
MedTrace (Stage~1) & 56.58 & 54.82 & 57.81 & 60.22 & 1.97 & 56.62 & 57.46 & 52.71 & 61.13 & 67.42 & 57.35 \\
MedTrace-9B & 61.89 & 63.12 & 61.72 & 63.57 & 0.79 & 62.41 & 61.94 & 61.24 & 64.12 & 69.70 & 62.61 \\
MedTrace-9B-Next & 58.43 & 58.64 & 60.55 & 61.59 & 1.32 & 60.54 & 58.39 & 57.88 & 60.47 & 62.88 & 59.56 \\
\midrule
\grouprow{12}{Answer-level RL algorithms}
GRPO & 56.07 & 56.81 & 55.86 & 57.50 & 0.65 & 55.69 & 56.20 & 54.52 & 61.13 & 62.88 & 56.61 \\
Dr.~GRPO & 57.42 & 56.31 & 56.25 & 57.62 & 0.62 & 57.46 & 55.89 & 55.81 & 60.47 & 59.85 & 57.14 \\
RLOO & 57.17 & 56.48 & 55.47 & 57.74 & 0.85 & 57.65 & 56.31 & 52.20 & 58.47 & 68.18 & 57.03 \\
DAPO & 56.07 & 53.82 & 57.81 & 55.76 & 1.42 & 55.32 & 54.74 & 54.01 & 59.80 & 60.61 & 55.66 \\
GSPO & 53.54 & 53.16 & 53.91 & 56.26 & 1.21 & 54.57 & 52.87 & 53.75 & 55.15 & 61.36 & 54.26 \\
\midrule
\grouprow{12}{Step-level RL methods}
MRPO & 53.46 & 55.32 & 55.86 & 57.37 & 1.40 & 54.76 & 55.89 & 52.71 & 54.82 & 61.36 & 55.17 \\
SRaR & 53.54 & 55.15 & 57.03 & 56.38 & 1.33 & 54.66 & 55.16 & 51.68 & 58.47 & 58.33 & 55.00 \\
\midrule
\grouprow{12}{Reward terms}
$-$ Per-image observation & 55.73 & 53.99 & 58.20 & 56.13 & 1.50 & 55.97 & 55.37 & 50.90 & 59.80 & 60.61 & 55.70 \\
$-$ Conclusion & 55.14 & 52.82 & 53.52 & 57.00 & 1.61 & 55.22 & 55.06 & 50.90 & 57.14 & 60.61 & 55.03 \\
$-$ Image index & 54.47 & 50.00 & 54.30 & 57.50 & 2.67 & 53.92 & 53.28 & 51.42 & 59.47 & 62.88 & 54.37 \\
$-$ Binding & 55.14 & 55.32 & 55.08 & 56.01 & 0.37 & 53.64 & 56.41 & 53.75 & 58.14 & 61.36 & 55.42 \\
\midrule
\grouprow{12}{Reward scoring}
$-$ Text-only judge (rules only) & 56.58 & 53.32 & 58.20 & 58.74 & 2.11 & 55.69 & 56.41 & 54.01 & 61.13 & 63.64 & 56.65 \\
$-$ Contrastive check & 59.53 & 58.47 & 58.59 & 59.85 & 0.59 & 59.14 & 60.17 & 56.85 & 58.47 & 63.64 & 59.31 \\
\midrule
\grouprow{12}{Credit assignment}
Segment $\rightarrow$ pooled & 55.90 & 55.81 & 55.08 & 56.26 & 0.43 & 56.06 & 55.37 & 53.49 & 57.81 & 61.36 & 55.91 \\
Segment $\rightarrow$ sequence (tie-free) & 55.56 & 52.99 & 57.42 & 57.13 & 1.76 & 55.50 & 56.10 & 52.97 & 55.81 & 60.61 & 55.63 \\
Segment $\rightarrow$ sequence ($\lambda_c$) & 55.48 & 52.99 & 55.08 & 54.77 & 0.95 & 54.10 & 54.54 & 53.75 & 54.82 & 63.64 & 54.72 \\
\midrule
\grouprow{12}{Data components}
$-$ Composed multi-image & 57.42 & 55.15 & 57.03 & 58.98 & 1.36 & 57.00 & 58.60 & 52.71 & 58.80 & 61.36 & 57.35 \\
$-$ Multi-slice volumes & 55.82 & 54.82 & 58.59 & 55.14 & 1.49 & 55.69 & 56.10 & 51.16 & 57.81 & 60.61 & 55.66 \\
\midrule
\grouprow{12}{Stage~2 (from MedTrace Stage~1)}
MedTrace-9B-Next & 58.43 & 58.64 & 60.55 & 61.59 & 1.32 & 60.54 & 58.39 & 57.88 & 60.47 & 62.88 & 59.56 \\
$-$ Graded F1 scoring & 56.49 & 54.82 & 58.59 & 57.87 & 1.44 & 56.34 & 55.68 & 55.30 & 58.14 & 68.18 & 56.72 \\
$-$ Short-answer set & 56.83 & 53.65 & 56.64 & 57.74 & 1.54 & 55.32 & 56.62 & 55.04 & 57.48 & 65.15 & 56.40 \\
RLOO instead of step-grounded RL & 57.42 & 55.15 & 58.20 & 59.85 & 1.69 & 56.72 & 57.56 & 57.62 & 59.14 & 63.64 & 57.70 \\
\bottomrule
\end{tabular}
\end{appendixfit}
\end{table}

\noindent\textbf{Observations.} The MedFrameQA breakdowns support the analysis in \cref{sec:exp-rl,sec:exp-ablation}. On four- and five-frame questions combined, MedTrace Stage~1 is above all seven RL baselines, by 2.35 to 3.95 points. On two- and three-frame questions combined, it is slightly below GRPO, Dr.~GRPO, and RLOO, by 0.34 to 1.06 points, but above DAPO, GSPO, MRPO, and SRaR, by 0.67 to 2.57 points. Removing the image-index term gives the largest spread across frame counts (\textit{SD} 2.67) and the lowest three-frame accuracy (50.00), and removing the multi-slice questions lowers five-frame accuracy by 5.08 points. Removing the contrastive check raises accuracy for two to four frames but not for five frames (59.85 vs.\ 60.22). In Stage~2, every variant is below MedTrace-9B-Next on average, by 0.27 to 0.86 points, and on MedFrameQA for every number of frames. Removing graded F1 scoring or the short-answer set lowers MedFrameQA accuracy by 2.84 and 3.16 points, and replacing step-grounded RL with RLOO lowers it by 1.86 points.

\begin{table}[tp]
\centering\small
\setlength{\tabcolsep}{4.5pt}
\caption{MedFrameQA accuracy (\%) of the ablation variants by body system. The second header row gives the number of questions. Abbreviations as in \cref{tab:app-medframeqa-system}.}
\label{tab:app-ablation-system}
\begin{appendixfit}
\begin{tabular}{l ccccccccc c}
\toprule
\textbf{Setting} & \textbf{CNS} & \textbf{RES} & \textbf{CIR} & \textbf{DIG} & \textbf{URI} & \textbf{REP} & \textbf{END} & \textbf{MSK} & \textbf{AUX} & \textbf{Overall} \\
& \scriptsize 254 & \scriptsize 230 & \scriptsize 201 & \scriptsize 402 & \scriptsize 216 & \scriptsize 473 & \scriptsize 251 & \scriptsize 578 & \scriptsize 246 & \scriptsize 2,851 \\
\midrule
Qwen3.5-9B & 52.76 & 57.83 & 57.21 & 51.99 & 50.93 & 51.80 & 62.95 & 54.67 & 53.66 & 54.44 \\
MedTrace (Stage~1) & 55.91 & 61.30 & 56.22 & 55.72 & 56.48 & 55.39 & 58.96 & 61.07 & 52.85 & 57.35 \\
MedTrace-9B & 61.42 & 65.65 & 65.17 & 59.45 & 59.26 & 61.95 & 66.14 & 62.46 & 65.04 & 62.61 \\
MedTrace-9B-Next & 57.48 & 61.74 & 64.68 & 57.21 & 63.43 & 54.76 & 64.94 & 59.86 & 58.94 & 59.56 \\
\midrule
\grouprow{11}{Answer-level RL algorithms}
GRPO & 56.30 & 63.91 & 58.21 & 56.72 & 51.39 & 52.85 & 61.75 & 56.75 & 54.88 & 56.61 \\
Dr.~GRPO & 55.91 & 61.30 & 57.21 & 55.72 & 58.33 & 55.18 & 58.96 & 58.30 & 54.88 & 57.14 \\
RLOO & 57.09 & 59.57 & 56.22 & 56.72 & 55.09 & 54.76 & 63.75 & 57.61 & 53.66 & 57.03 \\
DAPO & 55.51 & 60.43 & 54.73 & 53.73 & 56.02 & 53.91 & 56.18 & 56.40 & 56.10 & 55.66 \\
GSPO & 55.12 & 62.17 & 56.22 & 51.74 & 56.48 & 52.64 & 56.97 & 52.94 & 50.00 & 54.26 \\
\midrule
\grouprow{11}{Step-level RL methods}
MRPO & 52.76 & 56.09 & 58.21 & 52.49 & 56.94 & 53.28 & 60.96 & 56.75 & 51.22 & 55.17 \\
SRaR & 53.54 & 60.43 & 54.73 & 52.49 & 52.31 & 52.85 & 56.57 & 58.30 & 52.85 & 55.00 \\
\midrule
\grouprow{11}{Reward terms}
$-$ Per-image observation & 57.48 & 59.13 & 55.72 & 54.23 & 55.56 & 50.53 & 60.16 & 57.27 & 54.88 & 55.70 \\
$-$ Conclusion & 54.33 & 60.87 & 56.22 & 53.73 & 55.09 & 51.37 & 56.97 & 55.88 & 54.47 & 55.03 \\
$-$ Image index & 53.54 & 59.13 & 56.22 & 53.98 & 56.02 & 51.59 & 54.98 & 55.19 & 51.22 & 54.37 \\
$-$ Binding & 56.30 & 59.57 & 53.73 & 51.74 & 51.85 & 56.45 & 57.37 & 56.40 & 54.88 & 55.42 \\
\midrule
\grouprow{11}{Reward scoring}
$-$ Text-only judge (rules only) & 55.12 & 64.78 & 54.23 & 54.73 & 52.78 & 54.12 & 62.15 & 57.61 & 56.10 & 56.65 \\
$-$ Contrastive check & 56.30 & 62.17 & 60.70 & 56.47 & 59.26 & 55.18 & 66.53 & 60.90 & 60.16 & 59.31 \\
\midrule
\grouprow{11}{Credit assignment}
Segment $\rightarrow$ pooled & 56.69 & 59.13 & 56.72 & 54.23 & 54.63 & 52.22 & 56.18 & 57.27 & 58.94 & 55.91 \\
Segment $\rightarrow$ sequence (tie-free) & 54.72 & 62.17 & 53.23 & 53.98 & 54.63 & 53.28 & 58.96 & 56.23 & 55.69 & 55.63 \\
Segment $\rightarrow$ sequence ($\lambda_c$) & 56.30 & 58.70 & 52.74 & 51.74 & 53.24 & 54.55 & 57.37 & 55.54 & 52.85 & 54.72 \\
\midrule
\grouprow{11}{Data components}
$-$ Composed multi-image & 60.24 & 59.57 & 55.72 & 57.21 & 53.24 & 54.97 & 61.35 & 58.48 & 55.28 & 57.35 \\
$-$ Multi-slice volumes & 57.48 & 59.57 & 55.72 & 54.73 & 52.78 & 51.37 & 58.96 & 57.79 & 54.07 & 55.66 \\
\midrule
\grouprow{11}{Stage~2 (from MedTrace Stage~1)}
MedTrace-9B-Next & 57.48 & 61.74 & 64.68 & 57.21 & 63.43 & 54.76 & 64.94 & 59.86 & 58.94 & 59.56 \\
$-$ Graded F1 scoring & 55.91 & 60.43 & 57.21 & 53.98 & 55.56 & 54.55 & 62.95 & 57.61 & 54.88 & 56.72 \\
$-$ Short-answer set & 53.54 & 57.39 & 54.73 & 54.48 & 57.41 & 55.81 & 60.56 & 58.13 & 54.88 & 56.40 \\
RLOO instead of step-grounded RL & 54.72 & 60.00 & 60.20 & 54.98 & 58.80 & 56.24 & 62.15 & 58.48 & 56.50 & 57.70 \\
\bottomrule
\end{tabular}
\end{appendixfit}
\end{table}

\noindent\textbf{Per-image reading.} \Cref{tab:app-reading} gives the per-image reading accuracy behind \cref{fig:reading}. It is computed during Stage~1 training by matching each observation segment against its per-image reference. The comparison after 60 steps uses the same 816 questions for every variant, and $K\geq10$ groups the multi-slice questions from MSD volumes. Removing the per-image observation reward lowers reading accuracy for every $K$, from single images (48.7 vs.\ 100.0) to multi-slice volumes ($\approx$71 vs.\ $\approx$94).

\begin{table}[tbp]
\centering\small
\setlength{\tabcolsep}{3.5pt}
\caption{Per-image reading accuracy (\%) of Qwen3.5-9B during Stage~1 training. Top: by number of images $K$ after 60 steps, on the same 816 questions. $K\geq10$: multi-slice questions from MSD volumes, rounded to whole percent. Bottom: overall accuracy during training.}
\label{tab:app-reading}
\adjustbox{max width=\linewidth}{%
\begin{tabular}{l c cccccc}
\toprule
\textbf{Setting} & \textbf{All} & $K{=}1$ & $K{=}2$ & $K{=}3$ & $K{=}4$ & $K{=}5$ & $K{\geq}10$ \\
\midrule
\rowcolor{oursblue} MedTrace & 68.0 & 100.0 & 31.2 & 69.2 & 28.9 & 57.8 & $\approx$94 \\
Segment $\rightarrow$ pooled & 67.6 & 97.5 & 31.2 & 66.1 & 29.1 & 57.2 & $\approx$97 \\
Segment $\rightarrow$ sequence (tie-free) & 66.9 & 100.0 & 30.0 & 63.5 & 27.3 & 60.0 & $\approx$97 \\
Segment $\rightarrow$ sequence ($\lambda_c$) & 62.5 & 100.0 & 20.0 & 57.2 & 34.4 & 54.7 & $\approx$88 \\
$-$ Per-image observation & 47.7 & 48.7 & 25.0 & 48.5 & 25.4 & 32.8 & $\approx$71 \\
\bottomrule
\end{tabular}}

\vspace{6pt}
\adjustbox{max width=0.78\linewidth}{%
\begin{tabular}{l ccccc}
\toprule
\textbf{Training step} & 10 & 30 & 60 & 90 & 120 \\
\midrule
\rowcolor{oursblue} MedTrace & 52.3 & 66.8 & 68.0 & 70.8 & 68.1 \\
$-$ Per-image observation & 48.7 & 55.2 & 47.7 & 34.2 & 37.2 \\
\bottomrule
\end{tabular}}
\end{table}

\section{Data Construction Details}
\label{app:data}

\noindent\textbf{Schema.} Modalities are normalized to ten categories, and label text is normalized before matching.

\noindent\textbf{Multi-image composition.} Images in a question are drawn from the same source subset and task, and each group contains at least two distinct labels. The five templates ask which image shows a finding, which images show it (multi-select), how images match labels, how many images show it, and which two images share a label.

\noindent\textbf{Multi-slice questions.} Negative slices are restricted to the extent of the organ. A largest-lesion question is asked only when the largest lesion is at least 1.5 times the second largest. CT slices use clinical windows, and MRI slices are normalized to the 1st--99th intensity percentiles. Laterality questions are excluded because orientation conventions differ across volumes.

\noindent\textbf{Knowledge-grounded questions.} Questions ask about symptoms, causes, treatment, prognosis, or mechanisms. We remove questions whose stem or correct option reveals the label, exclude normal and negative labels, and keep only questions answered correctly by an independent model. Each question is paired with one or two images carrying the label.

\noindent\textbf{Short-answer questions.} We discard questions that depend on the options, such as ``which of the following'', and limit answers to 24 words.

\noindent\textbf{Isolation.} Images are compared using 64-bit perceptual hashes, including the left and right halves of composite images, with a Hamming-distance threshold of 6. Near-duplicate groups use a threshold of 3, so training and validation images do not overlap. Held-out OmniMedVQA subsets and 15\% of MSD patients form a development set.

\noindent\textbf{Difficulty calibration.} Questions that the base model always fails but whose step rewards vary are capped at 30\% of the data.

\section{Per-Frame Reading on KiTS23}
\label{app:kits23}

\noindent\textbf{Evaluation protocol.}
We construct a multi-slice reading evaluation from the 489 publicly labeled CT cases in KiTS23.\footnote{\url{https://kits-challenge.org/kits23/}.}
We derive slice labels from the renal-tumor masks. A positive slice has at least $20\,\mathrm{mm}^2$ of annotated tumor area, and a negative slice has a tumor-mask area of zero.
Automatic screening excludes eight cases without an eligible combination of positive and negative slices.
We reserve the first 40 cases in the case list (39 eligible) as a trial set to fix the area threshold.
The remaining 442 eligible cases form the evaluation set of 884 questions. Each case contributes one frame-selection question and one question asking how many frames show the tumor. Each question contains two to five slices from the same CT scan, for 1,558 positive and 1,244 negative frame instances across all questions.
All models use the same images, prompt, and output parser.

\noindent\textbf{Model variants.}
Alongside the Qwen3.5-9B base model, we evaluate four settings with the same CoT-enhanced Stage~1 training data and budget. The answer-and-format baseline uses only these two rewards. Pooled credit broadcasts local advantages to all response tokens. MedTrace (Stage~1) assigns local advantages to the corresponding segments. The per-image reward ablation removes only the observation reward from MedTrace (Stage~1).

\noindent\textbf{Metrics.}
Let $F$ denote that the predicted label of every input frame agrees with its mask-derived reference, and $A$ denote a correct final answer. We report $P(F)$, $P(A)$, and their joint and conditional rates, along with frame-level sensitivity and specificity. The joint rate $P(A\cap\neg F)$ uses all questions as its denominator and measures correct answers with at least one incorrect frame label. The masks verify tumor presence on the supplied slices. The evaluation does not include a human review of free-text findings.

\begin{table}[tp]
\centering\small
\setlength{\tabcolsep}{2.5pt}
\caption{Per-frame reading and answer accuracy on the 884 KiTS23 questions (\%). Positive recall and negative specificity are calculated over frame instances.}
\label{tab:app-kits23}
\begin{appendixfit}
\begin{tabular}{@{}lrrrrrrr@{}}
\toprule
\textbf{Setting} & $P(F)$ & $P(A)$ & $P(A\cap F)$ & $P(A\cap\neg F)$ & $P(F\mid A)$ & \shortstack{Pos.\\recall} & \shortstack{Neg.\\spec.} \\
\midrule
Qwen3.5-9B (base) & 30.77 & 35.41 & 30.77 & 4.64 & 86.90 & 51.03 & 73.47 \\
Answer + format rewards & 32.92 & 38.46 & 32.92 & 5.54 & 85.59 & 60.78 & 63.42 \\
Pooled credit & 36.09 & 38.80 & 36.09 & 2.71 & 93.00 & 59.31 & 71.54 \\
\rowcolor{oursblue} MedTrace (Stage~1) & \best{37.78} & 39.25 & \best{37.78} & \best{1.47} & \best{96.25} & 59.44 & \best{74.20} \\
MedTrace w/o per-image reward & 37.44 & \best{41.06} & 37.44 & 3.62 & 91.18 & \best{74.90} & 50.80 \\
\bottomrule
\end{tabular}
\end{appendixfit}
\end{table}

\noindent\textbf{Results.}
In \cref{tab:app-kits23}, MedTrace (Stage~1) reads all frames correctly on 37.78\% of questions, compared with 32.92\% for the answer-and-format baseline. The number of correct answers containing a frame error falls from 49 to 13. Relative to pooled credit, MedTrace (Stage~1) reads all frames correctly on 15 more questions (334 vs.\ 319) and gives fewer correct answers with a frame error (13 vs.\ 24). The difference in frame-level performance is concentrated in specificity (74.20\% vs.\ 71.54\%), with similar positive recall (59.44\% vs.\ 59.31\%).

\noindent\textbf{Frame-count breakdown.}
\Cref{tab:app-kits23-frames} shows that the largest gain in $P(F)$ for MedTrace (Stage~1) over pooled credit occurs at four frames (37.06\% vs.\ 27.06\%). The five-frame group favors pooled credit (30.60\% vs.\ 25.37\%).

\begin{table}[tp]
\centering\small
\setlength{\tabcolsep}{3pt}
\caption{KiTS23 results by number of input frames $K$. Each cell reports $P(F)$ and $P(A)$ in percent.}
\label{tab:app-kits23-frames}
\begin{appendixfit}
\begin{tabular}{@{}lcccc@{}}
\toprule
\textbf{Setting} & $K=2$ & $K=3$ & $K=4$ & $K=5$ \\
\midrule
Qwen3.5-9B (base) & 31.25 / 35.42 & 34.93 / 38.70 & 25.29 / 31.18 & 27.61 / 33.58 \\
Answer + format rewards & 36.46 / 45.14 & 35.27 / 40.07 & 27.06 / 30.59 & 27.61 / 30.60 \\
Pooled credit & 43.40 / 47.92 & 36.64 / 38.36 & 27.06 / 29.41 & 30.60 / 32.09 \\
\rowcolor{oursblue} MedTrace (Stage~1) & 43.06 / 44.44 & 38.70 / 40.41 & 37.06 / 37.65 & 25.37 / 27.61 \\
MedTrace w/o per-image reward & 44.44 / 50.00 & 39.04 / 41.78 & 32.94 / 35.29 & 24.63 / 27.61 \\
\bottomrule
\end{tabular}
\end{appendixfit}
\end{table}

\subsection{Qualitative Counting Example}
\label{app:kits23-case}

\begin{figure}[!hbp]
\centering
\small
\setlength{\tabcolsep}{3pt}
\renewcommand{\arraystretch}{1.12}
\begin{appendixfit}
\begin{tabular}{@{}lccccc@{}}
& \shortstack{\textbf{Frame 1}\\[-1pt]\footnotesize $z=121$}
& \shortstack{\textbf{Frame 2}\\[-1pt]\footnotesize $z=120$}
& \shortstack{\textbf{Frame 3}\\[-1pt]\footnotesize $z=114$}
& \shortstack{\textbf{Frame 4}\\[-1pt]\footnotesize $z=78$}
& \shortstack{\textbf{Final}\\\textbf{count}} \\[2pt]
& \includegraphics[width=0.16\linewidth]{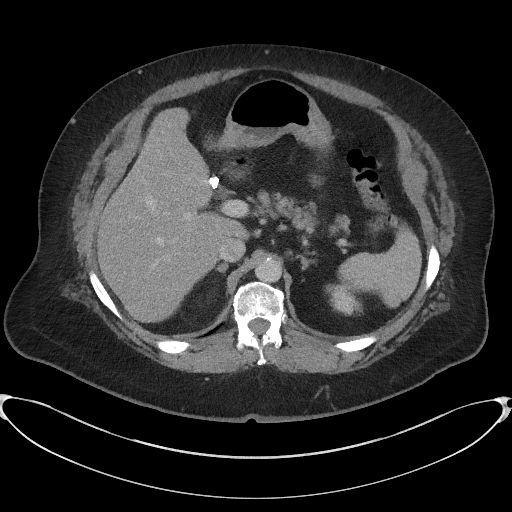}
& \includegraphics[width=0.16\linewidth]{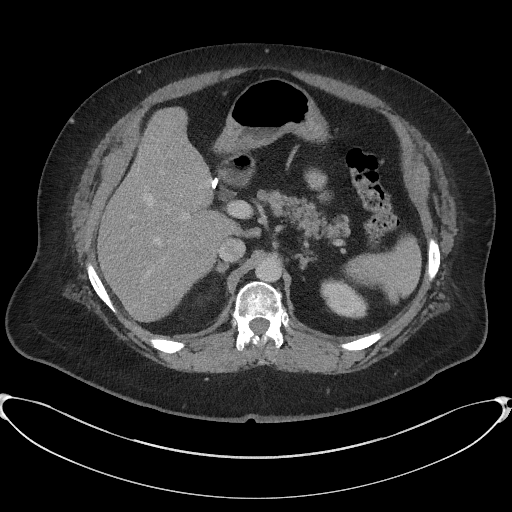}
& \includegraphics[width=0.16\linewidth]{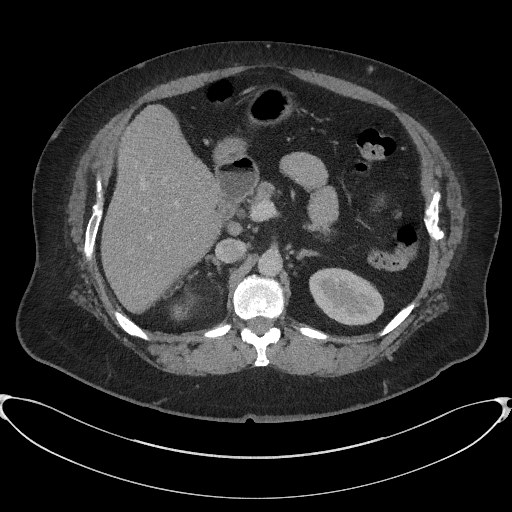}
& \includegraphics[width=0.16\linewidth]{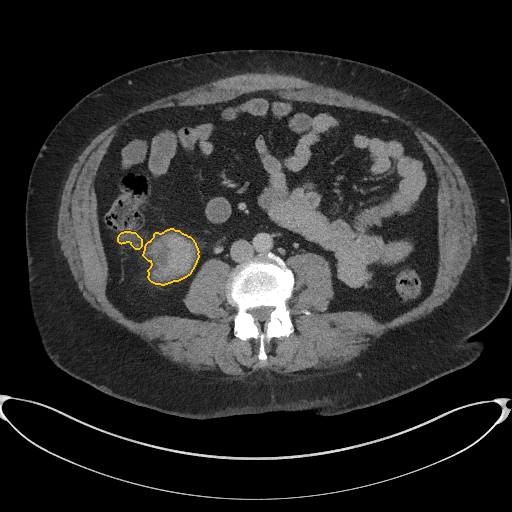}
& \\[2pt]
\midrule
\rowcolor{groupgray}
\textbf{Mask reference} & Absent & Absent & Absent & Present & \textbf{1} \\
Pooled credit & Absent & Absent
& \cellcolor{c8!12}\textcolor{c8!85!black}{\textbf{Present (FP)}}
& \cellcolor{c8!12}\textcolor{c8!85!black}{\textbf{Absent (FN)}} & \textbf{1} \\
\rowcolor{oursblue}
MedTrace (Stage~1) & Absent & Absent & Absent & Present & \textbf{1} \\
\bottomrule
\end{tabular}
\end{appendixfit}
\caption{\textbf{KiTS23 counting example}. The rows give the mask-derived reference and the parsed outputs of the indicated checkpoints. FP and FN denote a false positive and a false negative. The yellow contour on Frame~4 is a display-only overlay from the reference mask. Both checkpoints received the unmarked CT slices.}
\label{fig:app-kits23-case}
\end{figure}

\medskip
\noindent
The task in \cref{fig:app-kits23-case} is to count the frames that show a renal tumor. The pooled-credit model incorrectly marks Frame~3 as positive and Frame~4 as negative. This false positive and false negative cancel in the count, so its final answer is correct even with two frame-level errors. MedTrace (Stage~1) reads all four frames correctly and gives the same final count of one. The two outputs illustrate why the final count alone can hide errors in individual frames.

\section{Complete Case Study Responses}
\label{app:case}

\Cref{fig:qualitative} shows shortened outputs of Qwen3.5-9B and MedTrace. \Cref{fig:app-case-m3,fig:app-case-mf,fig:app-case-mf-others} give the full step-by-step responses of Qwen3.5-9B, MedTrace, Hulu-Med-7B, Lingshu-7B, and LLaVA-Med-7B to the same two questions.

% Appendix: complete responses for the two case-study questions of figures/case.tex.
% Sources (case.zip): m3_case_study_final.json (M3CoTBench uid 156) and
% mf_case_study_final.json (MedFrameQA large_intestine_diverticulitis_CT_zphJ3oMiqKs_141).
% Responses are verbatim; only Markdown (bold, headings, lists) is typeset and quotes are converted to LaTeX quotes.
% Model names: "FGRL-CoT (target_ext30)" = MedTrace-9B-Next (case a); "FGRL (step260)" = MedTrace-9B (case b).
% Uses \casebad, \casegood, \caseok, \caseno and tcolorbox skins from macro.tex.
\definecolor{acline}{HTML}{E8907E}  % coral border
\definecolor{achead}{HTML}{FCE3DC}  % title bar
\definecolor{acfill}{HTML}{FFF6F2}  % input row
\definecolor{acsep}{HTML}{D0614B}   % separator text
\newlength{\aclabw}\setlength{\aclabw}{68pt}
\tcbset{
  acrowstyle/.style={enhanced, frame hidden, borderline={0.5pt}{0pt}{acline, dash pattern=on 2pt off 1.5pt},
    arc=3pt, colback=white, boxsep=0pt, left=4pt, right=4pt, top=2.5pt, bottom=2.5pt, before skip=0pt, after skip=4pt},
  acours/.style={colback=oursblue!80},
}
% outer panel of one case: {title}
\newtcolorbox{accase}[1]{enhanced, arc=6pt, boxrule=0.8pt, titlerule=0.6pt, colframe=acline, colback=white,
  colbacktitle=achead, coltitle=black, fonttitle=\small\bfseries\itshape, halign title=center,
  boxsep=2pt, left=4pt, right=4pt, top=4pt, bottom=1pt, toptitle=2pt, bottomtitle=2pt,
  before skip=0pt, after skip=6pt, title={#1}}
% one dashed row: [options]
\newtcolorbox{acrowbox}[1][]{acrowstyle, #1}
\newcommand{\acfmt}{\scriptsize\raggedright\setlength{\parskip}{1.2pt}}
% one response row: [row options]{model}{answer and mark}; label column on the left, response on the right
\newenvironment{acresp}[3][]{%
  \begin{acrowbox}[#1]%
  \begin{minipage}[c]{\aclabw}\centering{\footnotesize\bfseries\itshape #2}\\[1pt]{\scriptsize #3}\end{minipage}\hspace{6pt}%
  \begin{minipage}[c]{\dimexpr\linewidth-\aclabw-6pt\relax}\acfmt}
  {\end{minipage}\end{acrowbox}}
% centered italic separator between dashed rules: {text}
\newcommand{\acdash}{{\color{acline}\xleaders\hbox to 5pt{\hss\rule[0.55ex]{2.5pt}{0.5pt}\hss}\hfill}}
\newcommand{\acsep}[1]{\par\noindent\acdash\hspace{6pt}{\footnotesize\itshape\color{acsep}\underline{#1}}\hspace{6pt}\acdash\par\vspace{3pt}}
% list item with hanging indent: {label}
\newcommand{\acitem}[1]{\par\hangindent=1.1em\hangafter=1\noindent\makebox[1.1em][l]{#1}}
% Leave room for the caption and page number if font metrics make a panel taller.
\newsavebox{\accasepanelbox}
\newenvironment{accasepanel}{%
  \begin{lrbox}{\accasepanelbox}\begin{minipage}{\linewidth}%
}{%
  \end{minipage}\end{lrbox}%
  \noindent\makebox[\linewidth][c]{%
    \ifdim\dimexpr\ht\accasepanelbox+\dp\accasepanelbox\relax>0.91\textheight
      \resizebox*{!}{0.91\textheight}{\usebox{\accasepanelbox}}%
    \else
      \usebox{\accasepanelbox}%
    \fi
  }\par
}

% ======================= case (a): M3CoTBench, single image =======================
\begin{figure}[tp]
\begin{accasepanel}
\begin{accase}{Case~(a):\ M3CoTBench (single image)}
\begin{acrowbox}[colback=acfill]
\begin{minipage}[c]{0.15\linewidth}\includegraphics[width=\linewidth]{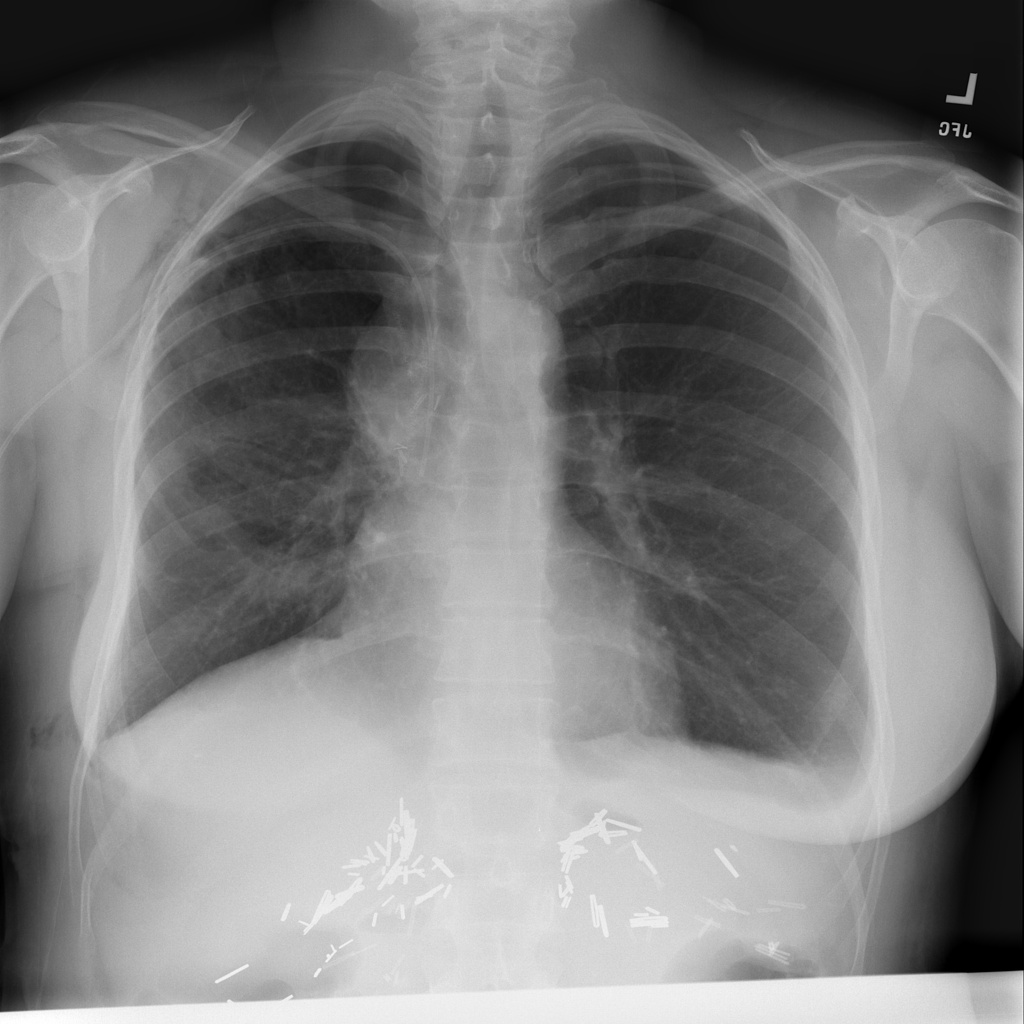}\end{minipage}\hspace{8pt}%
\begin{minipage}[c]{\dimexpr0.85\linewidth-8pt\relax}\scriptsize\raggedright
{\footnotesize\bfseries\itshape Question}\\[2pt]
\emph{What disease is shown in the image? (Select one option)}\\[2pt]
A.~Pneumonia\qquad B.~Pulmonary Edema\qquad C.~Pneumothorax\qquad D.~Pleural Effusion\hfill\textbf{Ground truth: C}
\end{minipage}
\end{acrowbox}
\acsep{Step-by-step responses}
\begin{acresp}{Qwen3.5-9B}{Answer: D \caseno}
Step 1 - Examination type: The image is a frontal chest radiograph (X-ray) of the thorax, showing the lungs, heart, ribs, and diaphragm.

Step 2 - Key image features: The most prominent finding is \casebad{the blunting of the costophrenic angles bilaterally, particularly on the right side where the angle is completely obscured}. There is also a general haziness at the lung bases that obscures the sharp definition of the diaphragm. The lung fields above these areas appear relatively clear without significant consolidation or interstitial markings. The cardiac silhouette appears normal in size. There are surgical clips visible in the upper abdomen, which are incidental findings.

Step 3 - Key conclusion: The blunting of the costophrenic angles and the obscuration of the diaphragmatic contours are \casebad{classic radiographic signs of fluid accumulation in the pleural space}. This finding is consistent with pleural effusion.

Step 4 - Additional analysis: Pneumonia typically presents as focal consolidation (white patches) within the lung parenchyma, often with air bronchograms. Pulmonary edema usually manifests as bilateral, symmetric, fluffy opacities, often with Kerley B lines and cardiomegaly. Pneumothorax is characterized by the presence of air in the pleural space, leading to the absence of lung markings and a visible visceral pleural line away from the chest wall. \casebad{None of these features are present here.} The findings are most specific for pleural effusion.

Final answer: D. Pleural Effusion
\end{acresp}
\begin{acresp}[acours]{MedTrace-9B-Next}{Answer: C \caseok}
Step 1 - Examination type: This is a frontal chest X-ray.

Step 2 - Key image features: The most prominent finding is \casegood{a visible pleural line in the right upper lung zone, with an absence of lung markings peripheral to this line}. This indicates the presence of air in the pleural space. There is also a small amount of subcutaneous emphysema (air in the soft tissues) noted in the right chest wall. The left lung field appears clear.

Step 3 - Key conclusion: \casegood{The radiographic signs of a pleural line with absent peripheral lung markings are diagnostic of a pneumothorax.}

Step 4 - Additional analysis: While there are surgical clips in the upper abdomen suggesting prior surgery, the acute finding in the chest is the pneumothorax. Pneumonia would typically present with consolidation or infiltrates. Pulmonary edema would show bilateral, often central, alveolar opacities and vascular congestion. Pleural effusion would manifest as blunting of the costophrenic angles and a meniscus sign, which is not the primary finding here.

Final answer: C. Pneumothorax
\end{acresp}
\acsep{Medical MLLMs}
\begin{acresp}{Hulu-Med-7B}{Answer: A \caseno}
To determine the correct diagnosis, I analyzed the chest X-ray image and applied clinical knowledge of radiographic findings associated with each condition. \casebad{The image shows a clear lung field without significant fluid accumulation or air outside the lungs}, ruling out Pulmonary Edema (B) and Pneumothorax (C). There is no evidence of pleural effusion, such as blunting of the costophrenic angles, which excludes option D. \casebad{The presence of patchy opacities in the right lung} suggests an infectious process consistent with pneumonia (A). Therefore, the most likely diagnosis is pneumonia.

The reasoning process involves analyzing the chest X-ray for specific features indicative of various conditions. The absence of fluid accumulation rules out Pulmonary Edema and Pleural Effusion. The lack of air outside the lungs eliminates Pneumothorax. The observed patchy opacities in the right lung align with the characteristics of pneumonia. Thus, the final answer is:

A. Pneumonia
\end{acresp}
\begin{acresp}{Lingshu-7B}{Answer: D \caseno}
To determine the disease shown in the chest X-ray, we need to evaluate the visual cues present in the image. First, let's consider the possibility of pneumonia (Option A). Pneumonia typically presents with localized opacities or consolidations in the lung fields, which are not evident in this image. Next, pulmonary edema (Option B) usually shows bilateral, diffuse opacities, often with a `bat-wing' pattern, which is also absent here. Pneumothorax (Option C) would show a visible pleural line with absence of vascular markings beyond it, indicating air in the pleural space, \casebad{but this is not observed}. Finally, pleural effusion (Option D) is characterized by blunting of the costophrenic angles and increased opacity in the lower lung zones due to fluid accumulation. \casebad{The image shows increased opacity in the lower lung fields and blunting of the costophrenic angles}, consistent with pleural effusion. Therefore, the most logical conclusion based on the visual evidence is pleural effusion.

\textbf{Final Answer: D. Pleural Effusion}
\end{acresp}
\begin{acresp}{LLaVA-Med-7B}{Answer: D \caseno}
\casebad{The chest X-ray shows a right-sided pleural effusion.} A pleural effusion is an abnormal accumulation of fluid in the pleural space, which is the area between the layers of tissue that line the lungs and the chest cavity. This can be caused by various conditions, such as infections, heart failure, or malignancies. In this case, the patient has a right-sided pleural effusion, which is visible on the chest X-ray.
\end{acresp}
\end{accase}
\end{accasepanel}
\caption{\textbf{Complete responses for case (a) of \cref{fig:qualitative}}, an M3CoTBench question answered step by step. Red and green text mark readings that lead to wrong and correct answers. With direct answering, Qwen3.5-9B answers D and MedTrace-9B-Next answers C.}
\label{fig:app-case-m3}
\end{figure}

% ======================= case (b): MedFrameQA, three CT frames =======================
\begin{figure}[tp]
\begin{accasepanel}
\begin{accase}{Case~(b):\ MedFrameQA (3 CT frames)}
\begin{acrowbox}[colback=acfill]
\begin{minipage}[c]{0.40\linewidth}
\includegraphics[width=0.32\linewidth]{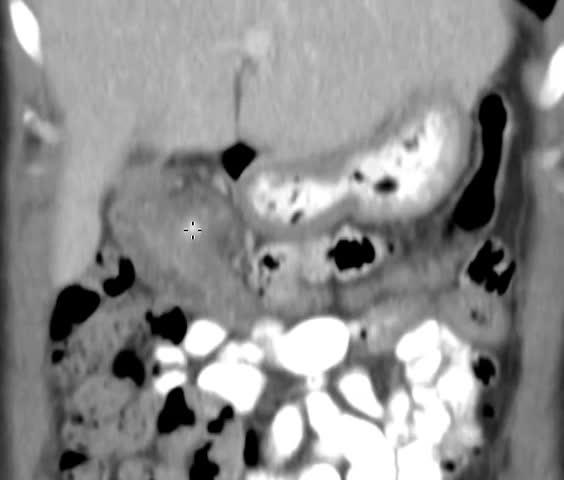}\hfill
\includegraphics[width=0.32\linewidth]{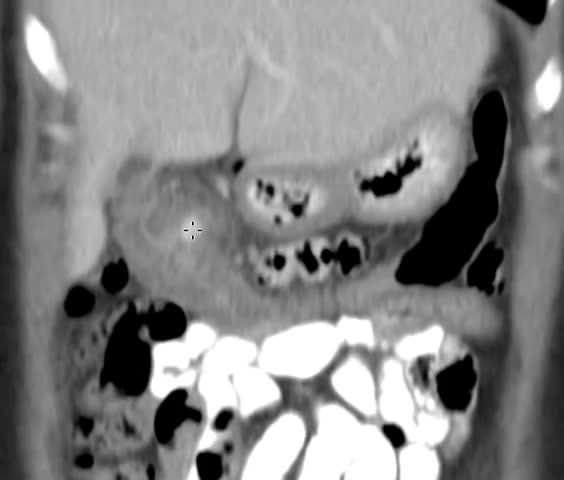}\hfill
\includegraphics[width=0.32\linewidth]{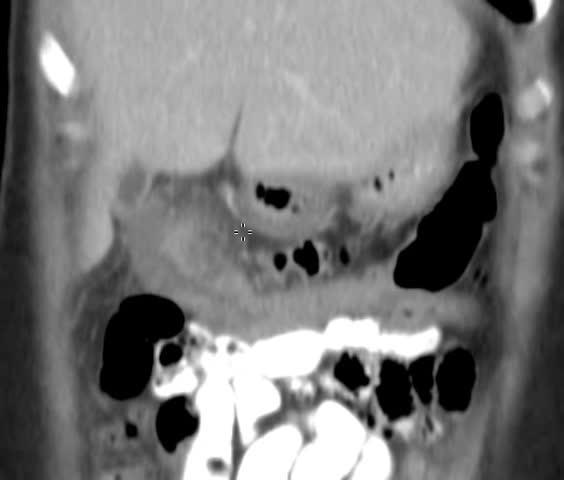}
\end{minipage}\hspace{8pt}%
\begin{minipage}[c]{\dimexpr0.60\linewidth-8pt\relax}\scriptsize\raggedright
{\footnotesize\bfseries\itshape Question}\\[2pt]
\emph{Based on the CT scan findings, what is the most likely diagnosis for the abnormality observed in the colon lumen, considering the presence of edema, a centrally positioned pocket of oral contrast, and its extension beyond the colon margin?}\\[2pt]
A.~Localized diverticulitis with abscess formation\\
B.~Colonic perforation with extraluminal contrast leakage\\
C.~Ischemic colitis with associated edema\\
D.~Crohn's disease with fistula formation\\
E.~Ulcerative colitis with pseudopolyps\\
F.~Colonic neoplasm with central necrosis\hfill\textbf{Ground truth: A}
\end{minipage}
\end{acrowbox}
\acsep{Step-by-step responses}
\begin{acresp}{Qwen3.5-9B}{Answer: B \caseno}
Based on the analysis of the provided CT scan images:

\textbf{Image 1:}\par
This coronal CT slice shows the abdominal cavity. In the region of the transverse colon, there is a distinct abnormality. The colonic wall appears thickened and edematous. Within the lumen, there is a pocket of oral contrast (the bright white material). Notably, \casebad{this contrast material appears to be extending beyond the confines of the bowel lumen into the surrounding tissues, suggesting a breach in the bowel wall}. A crosshair marker is placed near this area.

\textbf{Image 2:}\par
This image provides a slightly different view or slice, confirming the findings from the first image. The thickened, edematous segment of the colon is again visible. The central pocket of oral contrast is clearly seen, and \casebad{its irregular borders suggest it is leaking out of the normal lumen}. The surrounding fat stranding (increased density in the fat) indicates inflammation.

\textbf{Image 3:}\par
This image offers a broader view of the same region. It reinforces the observation of a localized area of pathology in the colon. \casebad{The contrast material is seen pooling and extending outside the expected smooth contour of the colon, which is a classic sign of perforation.} The adjacent bowel loops and other structures appear relatively unremarkable in comparison to the focal lesion.

\textbf{Integration and Diagnosis:}\par
The key features across all images are:
\acitem{1.}\textbf{Colonic Wall Edema/Thickening:} Indicates inflammation or injury.
\acitem{2.}\textbf{Central Pocket of Oral Contrast:} Suggests the contrast has entered the lumen but is not contained within it.
\acitem{3.}\textbf{Extension Beyond Colon Margin:} This is the critical finding. The presence of contrast material outside the bowel lumen is the radiological definition of a perforation.\par

Let's evaluate the options:
\acitem{\textbullet}\textbf{A. Localized diverticulitis with abscess formation:} While diverticulitis can cause perforation, the specific finding of a ``pocket of oral contrast'' extending out is more directly indicative of the perforation event itself rather than just an abscess (which would typically be a fluid collection).
\acitem{\textbullet}\textbf{B. Colonic perforation with extraluminal contrast leakage:} This option perfectly describes the visual evidence. The ``pocket of oral contrast'' is the ``extraluminal contrast leakage,'' and the context is a ``colonic perforation.''
\acitem{\textbullet}\textbf{C. Ischemic colitis with associated edema:} Ischemic colitis causes edema and wall thickening but does not inherently cause contrast to leak out unless a perforation has occurred as a complication. The primary finding here is the leak.
\acitem{\textbullet}\textbf{D, E, F:} These are chronic or neoplastic conditions that might lead to perforation, but the acute finding of contrast leakage points directly to the event of perforation.\par

Therefore, the most accurate diagnosis based on the specific finding of contrast leaking out of the colon is colonic perforation.

Answer: B
\end{acresp}
\end{accase}
\end{accasepanel}
\caption{\textbf{Case (b) of \cref{fig:qualitative}} shows the MedFrameQA question and the complete response of Qwen3.5-9B. Frames are in input order. With direct answering, Qwen3.5-9B answers B and MedTrace-9B answers A. \Cref{fig:app-case-mf-others} gives the remaining responses.}
\label{fig:app-case-mf}
\end{figure}

\begin{figure}[tp]
\begin{accasepanel}
\begin{accase}{Case~(b), continued}
\begin{acresp}[acours]{MedTrace-9B}{Answer: A \caseok}
Based on the analysis of the provided CT scan images:

\textbf{Image 1:} The coronal view of the abdomen shows the colon, specifically the ascending and transverse colon. There is abnormal thickening of the colonic wall. \casegood{The lumen of the colon appears to contain a pocket of oral contrast.} The wall of the colon appears edematous and irregular.

\textbf{Image 2:} This is a similar view, possibly from a slightly different slice or level. The findings of colonic wall thickening and the presence of oral contrast within the lumen are again visible. The wall appears to have lost its normal smooth contour.

\textbf{Image 3:} This image shows a more superior view of the colon. The abnormality appears to be localized to the ascending colon and possibly the hepatic flexure. The wall is thickened and there is a suggestion of extraluminal extension of the abnormality or fluid collection adjacent to the colon wall.

\textbf{Integration of Findings:}\par
The key findings are colonic wall thickening with edema and a centrally positioned pocket of oral contrast. The extension beyond the colon margin suggests inflammation or perforation. However, \casegood{the presence of a contained pocket of contrast and the pattern of wall thickening are most characteristic of localized diverticulitis with associated abscess formation}. The contrast is likely within a diverticulum or a contained perforation site. The edema of the wall supports an inflammatory process. While colonic perforation is a possibility, the description of a ``pocket'' of contrast \casegood{suggests a contained collection rather than free leakage}. Ischemic colitis typically presents with segmental thickening and air in the bowel wall, which is not clearly described. Crohn's disease and ulcerative colitis are chronic conditions that would likely show more extensive involvement or specific features like fistulas or pseudopolyps, which are not explicitly indicated. A neoplasm with necrosis is less likely given the context of edema and contrast pocket without a distinct mass. Therefore, localized diverticulitis with abscess formation is the most likely diagnosis.

Answer: A
\end{acresp}
\acsep{Medical MLLMs}
\begin{acresp}{Hulu-Med-7B}{Answer: B \caseno}
Answer: B
\end{acresp}
\begin{acresp}{Lingshu-7B}{Answer: B \caseno}
First, I will analyze the CT scan images provided. The images show an abnormality in the colon lumen characterized by edema and a centrally positioned pocket of oral contrast. Additionally, \casebad{there is evidence of the contrast extending beyond the colon margin, which suggests extravasation}. This finding is crucial in determining the diagnosis.

Next, I will evaluate each answer option:

A. Localized diverticulitis with abscess formation: Diverticulitis typically presents with localized inflammation and may form abscesses, but \casebad{it does not usually cause extravasation of contrast into the peritoneal cavity}.

B. Colonic perforation with extraluminal contrast leakage: This option fits well with the observed extravasation of contrast beyond the colon margin, indicating a perforation.

C. Ischemic colitis with associated edema: While ischemic colitis can cause edema, it does not typically result in extravasation of contrast.

D. Crohn's disease with fistula formation: Crohn's disease can cause fistulas, but the presentation here is more consistent with a perforation rather than a fistula.

E. Ulcerative colitis with pseudopolyps: Ulcerative colitis primarily affects the mucosa and submucosa, and while it can cause edema, it does not typically lead to extravasation of contrast.

F. Colonic neoplasm with central necrosis: Neoplasms can cause edema and may have central necrosis, but they do not typically result in extravasation of contrast.

Based on the analysis, the most likely diagnosis is B. Colonic perforation with extraluminal contrast leakage.

\textbf{Final Answer: B}
\end{acresp}
\begin{acresp}{LLaVA-Med-7B}{Answer: B \caseno}
The most likely diagnosis for the abnormality observed in the colon lumen, considering the presence of edema, a centrally positioned pocket of oral contrast, and its extension beyond the colon margin, is colonic perforation with extraluminal contrast leakage.
\end{acresp}
\end{accase}
\end{accasepanel}
\caption{\textbf{Remaining responses for case (b) of \cref{fig:qualitative}} from MedTrace-9B and the three medical MLLMs. The question and frames are shown in \cref{fig:app-case-mf}. Red and green text mark readings that lead to wrong and correct answers. Hulu-Med-7B outputs only the answer letter.}
\label{fig:app-case-mf-others}
\end{figure}

On the radiograph in case (a), no baseline reports a pleural line. Qwen3.5-9B and Lingshu-7B describe blunted costophrenic angles and answer pleural effusion. LLaVA-Med-7B simply states that there is a right-sided pleural effusion without describing any finding, and Hulu-Med-7B describes patchy opacities in the right lung and answers pneumonia. Qwen3.5-9B, Hulu-Med-7B, and Lingshu-7B each state that the signs of a pneumothorax are absent. MedTrace-9B-Next instead sees a pleural line with no lung markings beyond it and answers pneumothorax.

On the CT frames in case (b), every baseline answers colonic perforation. Qwen3.5-9B reads the contrast as leaking out of the lumen in each frame, and Lingshu-7B rules out diverticulitis because, it argues, diverticulitis does not usually cause contrast to leak. Hulu-Med-7B outputs only the answer letter. MedTrace-9B instead reads the contrast as a pocket inside the lumen, treats it as a contained collection rather than free leakage, and answers diverticulitis with abscess formation.

\section{Statistical Analysis}
\label{app:stats}

We report uncertainty for MedFrameQA and each of the four VQA test splits in
\cref{tab:app-stats}; intervals are Wilson score intervals over the questions,
and the VQA average uses the equal-weight mean of the four split accuracies
with a normal interval from the split-wise binomial variances.

For M3CoTBench, we report the direct-answer comparison of MedTrace-9B against its base model. The official M3CoTBench score is the mean of the GPT-4o and Llama-3.3-70B judge accuracies. The paired test uses the internal DeepSeek-V4.1-Flash judge. MedTrace-9B improves the answer accuracy from 55.42\% to 58.20\% under the judge, by 2.78 points (paired-bootstrap 95\% CI [0.28, 5.28], exact McNemar $p=0.031$). The corresponding official mean over the two judges is 57.92\% to 59.69\%.

\begin{table}[tp]
\centering\small
\setlength{\tabcolsep}{4pt}
\caption{95\% confidence intervals (\%) for the non-M3 benchmarks.
MedFrameQA intervals are Wilson intervals over 2,851 questions. The VQA
column is the equal-weight mean of PMC-VQA, SLAKE, PathVQA, and VQA-RAD, with a
normal interval from the four split-wise binomial variances. Point estimates
follow \cref{tab:main}.}
\label{tab:app-stats}
\begin{appendixfit}
\begin{tabular}{l cc}
\toprule
\textbf{Model} & \textbf{MedFrameQA} & \textbf{VQA Avg.} \\
\midrule
Qwen3.5-9B & 54.44 [52.61, 56.26] & 75.52 [73.85, 77.20] \\
\midrule
MedTrace-9B & 62.61 [60.82, 64.37] & 77.99 [76.35, 79.62] \\
MedTrace-9B-Next & 59.56 [57.75, 61.35] & 80.36 [78.82, 81.90] \\
\midrule
Qwen3.5-4B & 49.56 [47.73, 51.39] & 68.48 [66.58, 70.38] \\
\midrule
MedTrace-4B & 58.61 [56.79, 60.41] & 75.74 [74.01, 77.47] \\
MedTrace-4B-Next & 53.84 [52.01, 55.66] & 77.31 [75.61, 79.01] \\
\bottomrule
\end{tabular}
\end{appendixfit}
\end{table}

\begin{table}[tp]
\centering\small
\setlength{\tabcolsep}{4pt}
\caption{Significant paired McNemar tests on the four VQA test splits.
$\Delta$ is in percentage points and $p$ is the exact two-sided McNemar
$p$-value over the shared questions. Each split was evaluated with the same
training-format prompt and parser. The PathVQA and PMC-VQA rows report results
for individual splits. VQA Avg. is the mean across the four splits. Tests are
uncorrected for multiple comparisons. The corresponding gains on SLAKE and
VQA-RAD were not significant and are omitted.}
\label{tab:app-mcnemar-vqa}
\begin{appendixfit}
\begin{tabular}{l cc}
\toprule
\textbf{Benchmark / comparison} & $\Delta$Accuracy & $p$ \\
\midrule
PathVQA: MedTrace-9B $-$ Qwen3.5-9B & +8.89 & $<10^{-20}$ \\
PathVQA: MedTrace-9B-Next $-$ Qwen3.5-9B & +10.80 & $<10^{-20}$ \\
PathVQA: MedTrace-4B $-$ Qwen3.5-4B & +10.59 & $<10^{-20}$ \\
PathVQA: MedTrace-4B-Next $-$ Qwen3.5-4B & +8.45 & $<10^{-20}$ \\
\midrule
PMC-VQA: MedTrace-9B-Next $-$ Qwen3.5-9B & +2.40 & 0.008 \\
PMC-VQA: MedTrace-4B $-$ Qwen3.5-4B & +2.40 & 0.009 \\
\midrule
VQA Avg.: MedTrace-9B $-$ Qwen3.5-9B & +4.78 & $<10^{-15}$ \\
VQA Avg.: MedTrace-9B-Next $-$ Qwen3.5-9B & +7.07 & $<10^{-15}$ \\
VQA Avg.: MedTrace-4B $-$ Qwen3.5-4B & +6.92 & $<10^{-15}$ \\
VQA Avg.: MedTrace-4B-Next $-$ Qwen3.5-4B & +4.86 & $<10^{-15}$ \\
\bottomrule
\end{tabular}
\end{appendixfit}
\end{table}

For the KiTS23 frame-reading study in \cref{app:kits23}, we use a
patient-clustered bootstrap: each replicate resamples cases and keeps both
questions from a sampled case. MedTrace (Stage~1) obtains
$P(F)=37.78\%$ [33.48, 42.31], $P(A)=39.25\%$ [34.84, 43.67], and
$P(A\cap\neg F)=1.47\%$ [0.68, 2.26]. Its paired $P(F)$ gains are
$+4.86$ points [0.90, 8.94] over the answer+format baseline and
$+7.01$ points [2.94, 11.20] over Qwen3.5-9B. The corresponding paired
$P(A\cap\neg F)$ reductions are 4.07 [2.60, 5.66] and 3.17 [1.81, 4.64]
points, respectively. Exact McNemar tests give $p=3.5\times10^{-5}$ for the
$P(F)$ gain and $p=0.034$ for the $P(A)$ gain over Qwen3.5-9B.

\section{Limitations}
\label{app:limitations}
Verification is partial: a reference checks only the property its annotation supports, so free-form details beyond the label remain unverified, and statements resolved by the text-only judge inherit its errors. In addition, MedTrace is a research model that has not been validated for clinical use.

\end{document}